%% file: iclr2027_conference.tex
\documentclass{article} % For LaTeX2e
\usepackage{iclr2027_conference,times}

\iclrfinalcopy
\input{math_commands.tex}

\usepackage{url}            % simple URL typesetting
\usepackage[dvipsnames]{xcolor}
\usepackage[utf8]{inputenc} % allow utf-8 input
\usepackage[T1]{fontenc}    % use 8-bit T1 fonts
\usepackage[colorlinks=true, citecolor=Green]{hyperref}       % hyperlinks
\usepackage{booktabs}       % professional-quality tables
\usepackage{amsfonts}       % blackboard math symbols
\usepackage{nicefrac}       % compact symbols for 1/2, etc.
\usepackage{microtype}      % microtypography
\usepackage{xcolor}         % colors
\usepackage{enumitem}
\usepackage{amsmath}
\usepackage{multirow}
\usepackage{booktabs} 
\usepackage{makecell}  
\usepackage[table]{xcolor}
\usepackage{graphicx}
\usepackage[most]{tcolorbox}
\usepackage{algorithm}
\usepackage{algpseudocode}
\usepackage{wrapfig}
\usepackage{multirow}
\usepackage{longtable}
\usepackage{capt-of}

\makeatletter
\newcommand{\TightAlgorithmSpacing}{%
    \setlength{\topsep}{0pt}%
    \setlength{\partopsep}{0pt}%
    \setlength{\@topsep}{0pt}%
    \setlength{\@topsepadd}{0pt}%
}
\makeatother

\makeatletter
\newif\if@appendixtoc
\@appendixtocfalse
\newcommand{\appendixTOCstart}{\global\@appendixtoctrue}

\let\old@contentsline\contentsline
\renewcommand{\contentsline}[4]{%
  \if@appendixtoc
    \old@contentsline{#1}{#2}{#3}{#4}%
  \fi
}
\makeatother

\title{MedScissor: Towards General and Efficient Medical Image Understanding with Vision-Language Models}

\author{
\makebox[\dimexpr\textwidth-2\tabcolsep\relax][c]{%
    \bfseries
    Junxi Wang\textsuperscript{1},
    Te Sun\textsuperscript{2},
    Xuyang Liu\textsuperscript{3},
    Feng Wu\textsuperscript{1},
    Hao Yang\textsuperscript{1},
}\\[0.1em]
\makebox[\dimexpr\textwidth-2\tabcolsep\relax][c]{%
    \bfseries
    Chishui Chen\textsuperscript{1},
    Siyuan Li\textsuperscript{4},
    Xinhua Zeng\textsuperscript{1}\thanks{Corresponding author.}
}\\[0.3em]
\makebox[\dimexpr\textwidth-2\tabcolsep\relax][c]{%
    \normalfont
    \textsuperscript{1}Fudan University,\quad
    \textsuperscript{2}Shanghai Jiao Tong University,\quad
    \textsuperscript{3}HKPolyU,\quad
    \textsuperscript{4}HIT
}\\[0.3em]
\makebox[\dimexpr\textwidth-2\tabcolsep\relax][c]{%
    \normalfont\texttt{junxiwang182@gmail.com}
}
}

\begin{document}

\maketitle
\vspace{-1em}
\begin{abstract}
Medical vision-language models have shown substantial promise across various medical tasks. However, the large number of visual tokens generated from medical images introduces significant computational and inference overhead. Existing approaches either rely on internal attention signals, complicating their direct compatibility with efficient attention mechanisms such as FlashAttention, or are primarily designed for 3D medical imaging, limiting their applicability to broader medical imaging scenarios. To address these limitations, we propose \textbf{MedScissor}, a general and efficient visual token compression framework for medical vision-language models. Specifically, MedScissor first combines the semantic similarity score and neighborhood consistency score of medical visual tokens to identify redundant relationships among tokens, and then progressively merges related groups until the target compression budget is reached. Finally, MedScissor jointly considers local centrality score and global deviation score to retain one representative token with complementary information from each group. Extensive experiments demonstrate the effectiveness of MedScissor across diverse scenarios. On six representative 2D medical imaging benchmarks, MedScissor reduces the number of visual tokens by \textbf{50\%} while retaining \textbf{98.6\%} of the original performance, achieving a \textbf{1.4$\times$} prefill speedup and a \textbf{49.2\%} reduction in KV cache usage. On two representative 3D medical imaging benchmarks, MedScissor reduces the number of visual tokens by \textbf{70\%} while retaining \textbf{99.0\%} of the original performance, achieving a \textbf{2.1$\times$} prefill speedup and a \textbf{65.6\%} reduction in KV cache usage. \textcolor{Green}{\textit{Our code is available at https://github.com/Celina-love-sweet/MedScissor.}}
\end{abstract}

\section{Introduction}

\begin{figure*}[t]
  \centering  
  \includegraphics[width=\textwidth]{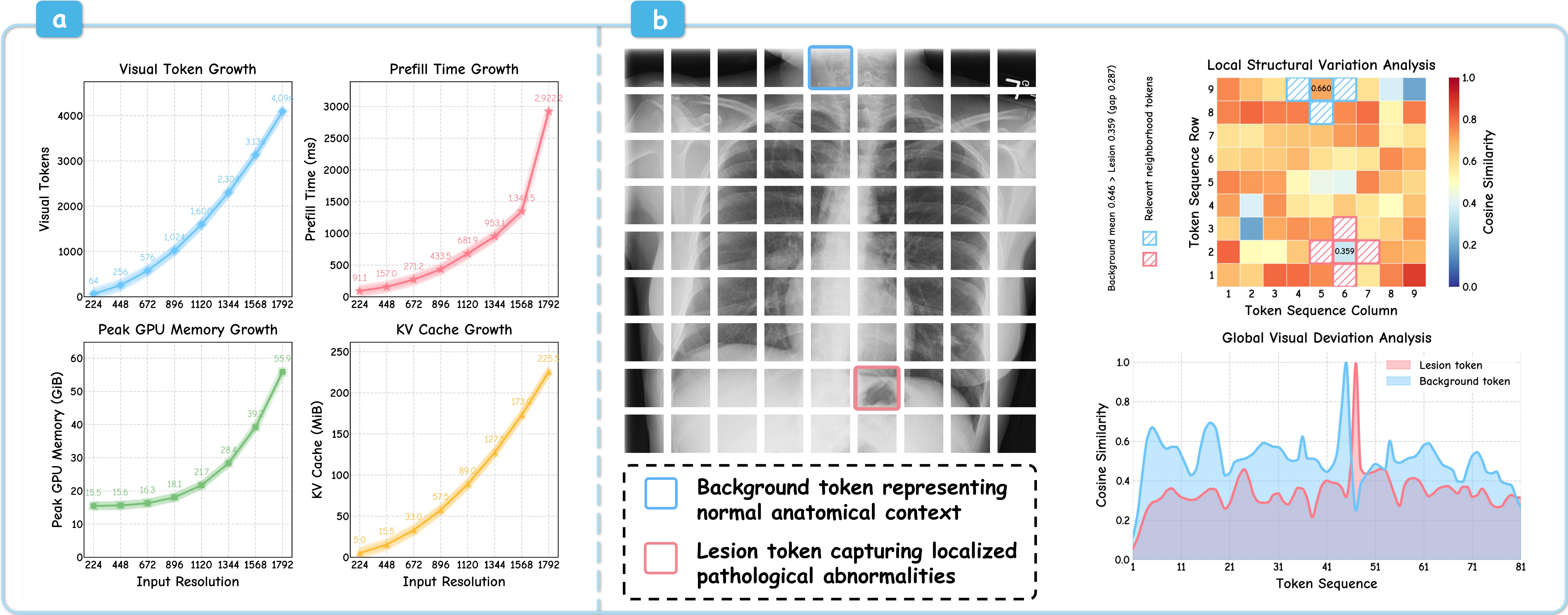}  
  \vspace{-15pt}
  \caption{\textbf{(a) Significant inference overhead from high-resolution medical images.} As image resolution increases, inference overhead such as \textit{KV Cache usage} and \textit{Prefill Time} increase significantly. \textbf{(b) Local structural variation and global visual deviation of medical visual tokens.} In the heatmap, lesion tokens exhibit \textit{lower neighborhood similarity} than background tokens, while their \textit{overall similarity to the image token sequence} is also generally lower than that of background tokens.}
  \label{Fig1}
\vspace{-15pt}
\end{figure*}

The rapid development of vision-language models (VLMs) \citep{LLaVA2023, Qwen-VL2025, zhu1} has driven the emergence of medical vision-language models (Medical VLMs) \citep{Med-PaLM2024, MedGemma2025}. By integrating visual and textual information, Medical VLMs can jointly model medical images and clinical texts, demonstrating great potential in medical visual question answering \citep{LLaVA-Med2023, PMC-VQA2023}, assisted diagnosis \citep{Med-Flamingo2023, SkinGPT42024}, and radiology report generation \citep{R2genGPT2023, RadVLM2026}. However, as the resolution of medical images increase, Medical VLMs need to process an ever-growing number of visual tokens, as shown in Figure~\ref{Fig1}\textcolor{red}{(a)}, posing significant computational and inference challenges.

Although visual token compression methods have achieved significant progress in general image \citep{PyramidDrop2024, CDPruner2026} and video domains \citep{FlashVID2026, V-CAST2026}, medical images exhibit unique structural characteristics and information distributions. Existing compression methods still suffer from the following \textbf{\textit{three key limitations}} when applied to Medical VLMs:

\textbf{(I) Lack of Medical Adaptation.} Critical diagnostic regions in medical images often exhibit low visual saliency and local sparsity, making generic visual token compression methods \citep{ToMe2022, FastV2024} prone to removing clinical evidence when transferred to medical scenarios.

\textbf{(II) Limited Scenario Coverage.} Existing medical visual token compression methods are primarily designed for 3D medical imaging \citep{MedPruner2026, CARVE2026}, while their direct application to broader 2D medical imaging scenarios may not achieve optimal performance.

\textbf{(III) Poor Deployment Compatibility.} Existing methods often rely on attention signals from the vision encoder \citep{MedPruner2026, CARVE2026} or access internal LLM information \citep{FastV2024, SparseVLM2024} for token compression, increasing adaptation complexity and limiting compatibility with inference frameworks such as FlashAttention.

Therefore, developing an architecture-friendly and generalizable visual token compression method for diverse medical scenarios remains an important challenge. To bridge this gap, we analyze visual token distributions in medical images and identify \textbf{\textit{two key characteristics:}}

\textbf{(I) Local Structural Variation.} As shown in Figure~\ref{Fig1}\textcolor{red}{(b)}, lesion tokens exhibit lower neighborhood similarity than background tokens. In this example, the average similarity is only \textbf{0.359} for the lesion token, compared with \textbf{0.634} for background tokens. This indicates that \textbf{\textit{lesion regions disrupt local spatial continuity, exhibiting stronger local structural variation}}.

\textbf{(II) Global Visual Deviation.} As shown in Figure~\ref{Fig1}\textcolor{red}{(b)}, the background token at \textbf{(5,9)} exhibits higher similarity to the entire image token sequence than the lesion token at \textbf{(6,2)} across most positions. This indicates that \textbf{\textit{lesion tokens tend to deviate more from the global visual pattern dominated by background regions, exhibiting stronger global visual deviation}}.

Our analysis suggests that medical visual token compression should consider local structural variation and global visual deviation. We propose \textbf{MedScissor}, a general, efficient visual token compression framework for Medical VLMs. \textbf{Semantic-Neighborhood Grouping} combines semantic similarity and neighborhood consistency scores to identify token redundancy. \textbf{Progressive Group Merging} iteratively merges tokens into groups to meet the target compression budget. \textbf{Representative Token Selection} integrates local centrality and global deviation scores to select one original token per group, preserving representative and complementary visual information. Our contributions are as follows:

\begin{itemize}[leftmargin=1em, itemsep=0pt, topsep=0pt]
    \item \textbf{Existing Limitation Analysis.} We identify \textbf{three key limitations} of existing visual token compression methods for Medical VLMs, including insufficient medical adaptation, limited scenario coverage, and poor deployment compatibility in practical applications.
    \item \textbf{General Compression Framework.} Based on the above analysis, we propose \textbf{MedScissor}, a general medical visual token compression framework that leverages local structural variation and global visual deviation to effectively preserve critical visual information.
    \item \textbf{Excellent Empirical Performance.} Across six representative 2D and two representative 3D medical imaging benchmarks, MedScissor retains \textbf{98.6\%} and \textbf{99.0\%} of the original performance while reducing visual tokens by \textbf{50\%} and \textbf{70\%}, respectively, achieving \textbf{1.4$\times$} and \textbf{2.1$\times$} prefill speedups with \textbf{49.2\%} and \textbf{65.6\%} reductions in KV cache usage.
\end{itemize}

\section{Related Work}

\subsection{Medical Vision-Language Models}

Medical vision-language models \citep{MedGemma2025, zhu2, SeVeR2026, Photon2026, zhu3} have rapidly advanced by jointly modeling medical images and clinical texts, integrating visual information with medical knowledge. With the development of general vision-language models \citep{BLIP2022, LLaVA2023}, Medical VLMs have demonstrated strong potential in medical visual question answering \citep{LLaVA-Med2023}, assisted diagnosis \citep{SkinGPT42024}, and radiology report generation \citep{R2genGPT2023}. Early Medical VLMs adapted general vision-language models to the medical domain through medical image-text data and instruction tuning \citep{LLaVA-Med2023, PathAsst2024}. Subsequently, medical multimodal foundation models further incorporated medical knowledge and multimodal data, enhancing generalization across complex medical tasks \citep{MedMO2026, MedGPT-OSS2026}. However, high-resolution medical images often produce numerous visual tokens, increasing the computational and memory overhead of Medical VLM inference \citep{ViTos2026, MedPruner2026, MedARC2026, CARVE2026}. Therefore, reducing visual tokens while preserving critical information has become an important direction for improving Medical VLM efficiency.

\subsection{Visual Token Compression}

Visual token compression methods \citep{rLiVS2025, VideoChat-Online2025, VidCom2-2025, D2Pruner2026, luo2026st, zhu4, diao2025learning} aim to reduce the number of tokens while preserving critical visual information, thereby reducing computational and inference overhead. Based on their compression strategies, existing methods can mainly be categorized into three types: attention-based, similarity-based, and diversity-based approaches. Attention-based methods \citep{FastV2024, SparseVLM2024} leverage internal attention mechanisms to estimate token importance and retain informative tokens. Similarity-based methods \citep{ToMe2022, LLaVA-Prumerge2025} reduce redundancy by merging semantically similar tokens, while diversity-based methods \citep{DART2025, DivPrune2025} preserve representative tokens by modeling information differences among tokens. However, these methods are primarily designed for natural image and video scenarios, overlooking the unique characteristics of medical images. Recently, medical visual token compression methods \citep{ViTos2026, MedPruner2026, MedARC2026, CARVE2026} have attracted increasing attention, but existing approaches mainly focus on 3D medical imaging scenarios \citep{MedPruner2026, MedARC2026, CARVE2026}, while compression methods for broader 2D medical imaging scenarios remain underexplored.

\section{Methodology}

\subsection{Overview}

\begin{figure*}[t]
  \centering  
  \includegraphics[width=\textwidth]{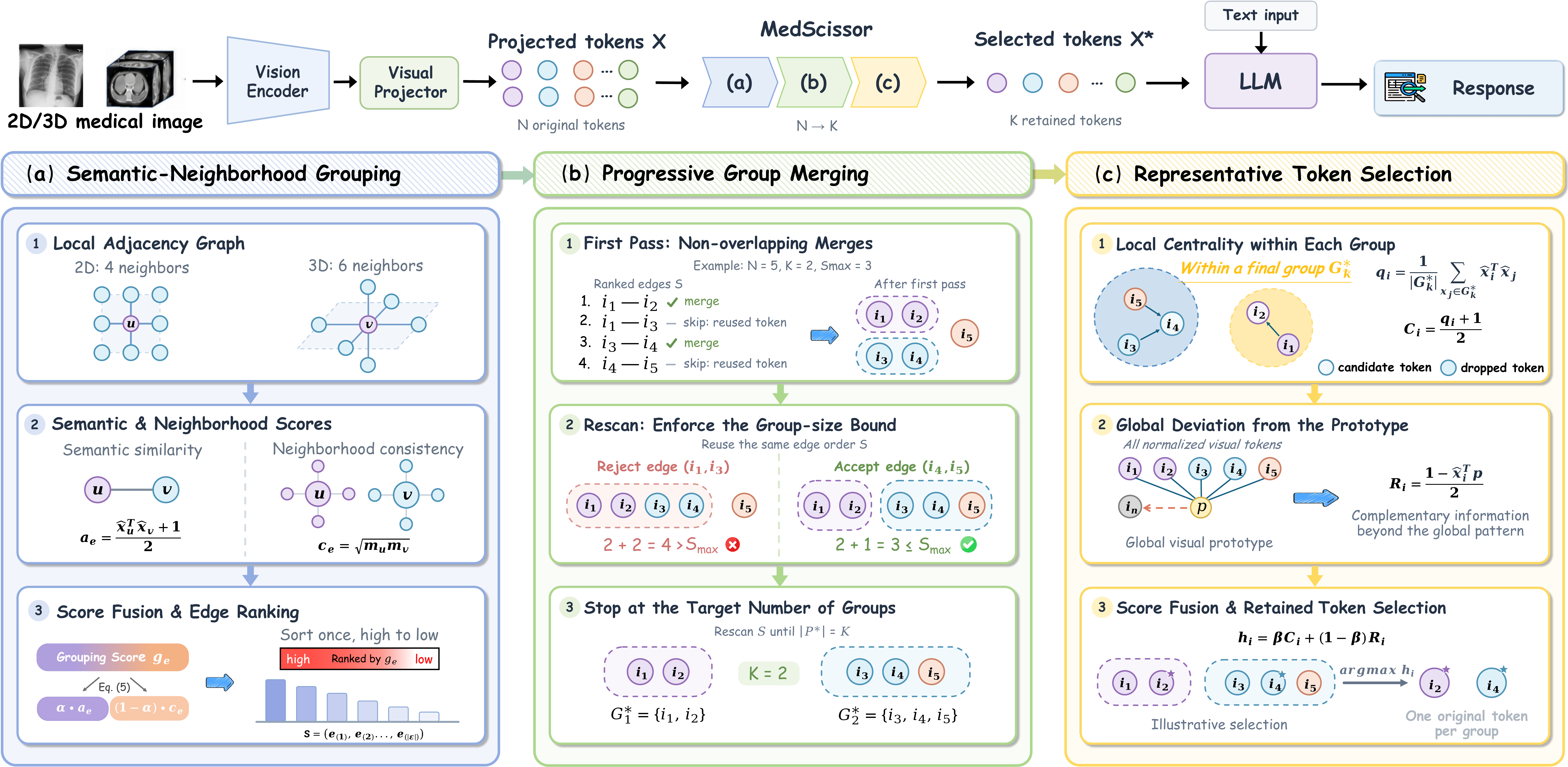}  
  \vspace{-20pt}
  \caption{\textbf{The overview of MedScissor.} MedScissor exploits semantic and spatial characteristics of medical images to remove redundant visual tokens while retaining critical visual information.}
  \label{Fig2}
\vspace{-12pt}
\end{figure*}

The overview of MedScissor is illustrated in Figure~\ref{Fig2}. The framework consists of three modules, enabling efficient compression while preserving representative and complementary information.

\subsection{Semantic-Neighborhood Grouping}

Given an input medical image \(I\), we first obtain its projected visual token features by sequentially applying the vision encoder \(E(\cdot)\) and visual projector \(M(\cdot)\):
\begin{equation}
X=M(E(I))=\{x_i\}_{i=1}^{N}, \qquad x_i\in\mathbb{R}^{D},
\label{eq1}
\end{equation}
where \(N\) and \(D\) denote the number of visual tokens and the feature dimension, respectively.

For a 2D medical image, the visual tokens form an \(H\times W\) grid with \(N=H\times W\), where \(H\) and \(W\) denote the grid height and width. For a 3D medical image, the tokens form an \(H\times W\times Z\) grid with \(N=H\times W\times Z\), where \(Z\) denotes the depth dimension. We then perform \(L_2\) normalization on each token feature, obtaining \(\hat{x}_i=x_i/\|x_i\|_2\).

Based on spatial positions, we construct a local adjacency graph \(\mathcal{G}=(\mathcal{V},\mathcal{E})\). For 2D images, token \((h,w)\) is connected to its horizontal and vertical neighbors \((h\pm1,w)\) and \((h,w\pm1)\). For 3D images, we additionally connect depth neighbors \((h,w,z)\) and \((h,w,z\pm1)\).

For each local edge \(e=(u,v)\in\mathcal{E}\), we define the \textit{semantic similarity score} as:
\begin{equation}
a_e=\frac{\hat{x}_u^{\mathsf{T}}\hat{x}_v+1}{2},
\label{eq2}
\end{equation}
where \(a_e\in[0,1]\) denotes the normalized cosine similarity between adjacent tokens \(u\) and \(v\). A higher \(a_e\) indicates that the two tokens exhibit stronger semantic consistency, making them more suitable to be connected and grouped together.

We further compute the average neighborhood support of token \(i\):
\begin{equation}
m_i=\frac{1}{\deg(i)}\sum_{e\ni i}a_e,
\label{eq3}
\end{equation}
where \(\deg(i)\) denotes the number of neighbors of token \(i\). For an edge \(e=(u,v)\), the \textit{neighborhood consistency score} is defined as:
\begin{equation}
c_e=\sqrt{m_um_v}.
\label{eq4}
\end{equation}
A higher \(c_e\) indicates that both tokens maintain strong consistency with their local neighborhoods, suggesting that they are more likely to lie in a region with similar and redundant features.

Finally, we combine the two scores to obtain the \textit{semantic-neighborhood score}:
\begin{equation}
g_e=\alpha a_e+(1-\alpha)c_e,
\label{eq5}
\end{equation}
where \(\alpha\) is a weighting coefficient that balances the two scores. We sort all local edges according to \(g_e\) in descending order and obtain the ordered edge sequence \(\mathcal{S}=\left(e_{(1)},e_{(2)},\ldots,e_{(|\mathcal{E}|)}\right)\), where \(g_{e_{(1)}}\ge g_{e_{(2)}}\ge\cdots\ge g_{e_{(|\mathcal{E}|)}}\). The sequence \(\mathcal{S}\) is then used as the input to the next module.

\subsection{Progressive Group Merging}

Given the ordered edge sequence \(\mathcal{S}\), we progressively merge visual tokens into target groups. Given a compression ratio \(r\), the target number of retained tokens is \(K=\lfloor N(1-r)\rfloor\). Initially, each token forms an independent group, denoted as \(\mathcal{P}=\{G_i\}_{i=1}^{N}\), where \(G_i=\{x_i\}\).

During merging, for two connected groups \(G_u\) and \(G_v\), we only perform merging when the resulting group size satisfies:
\begin{equation}
|G_u|+|G_v|\leq S_{\max}=\gamma/(1-r),
\label{eq6}
\end{equation}
where \(\gamma\) controls the maximum size of a single token group. The two groups are then merged into a new group \(G_{uv}=G_u\cup G_v\).

First, we scan the ordered edge sequence \(\mathcal{S}\) and prioritize forming non-overlapping token groups. For an edge \(e_{(i)}=(u,v)\in\mathcal{S}\), the merging operation is performed only when both \(u\) and \(v\) have not participated in merging. After this stage, the partition is updated as \(\mathcal{P}'=\{G'_k\}\). This strategy restricts each token to participate in at most one merge, preventing a highly similar token from continuously absorbing multiple neighbors and forming oversized local groups.

If the number of groups remains larger than \(K\), we rescan \(\mathcal{S}\) and continue merging. At this stage, each edge \(e_{(j)}=(s,t)\in\mathcal{S}\) connects the current groups containing tokens \(s\) and \(t\). If the merging constraint is satisfied, we merge the two connected groups into a new group as \(G'_{st}=G'_s\cup G'_t\).

This process iteratively merges groups along \(\mathcal{S}\) until the number of groups is reduced to \(K\). Throughout the process, we directly reuse the edge ordering generated by the semantic-neighborhood score without recomputing inter-group similarity.

Finally, we obtain \(K\) visual token groups, denoted as:
\begin{equation}
\mathcal{P}^{*}=\{G^{*}_k\}_{k=1}^{K}.
\label{eq7}
\end{equation}
The resulting partition \(\mathcal{P}^{*}\) is subsequently fed into the next module.

\setlength{\intextsep}{0pt}

\begin{wrapfigure}{r}{0.50\textwidth}
\begin{minipage}[t]{\linewidth}
\setlength{\parindent}{0pt}
\setlength{\parskip}{0pt}

\kern0pt
\hrule height 1pt
\kern3pt

\noindent\textbf{Algorithm: MedScissor Compression Pipeline}\par

\kern3pt
\hrule height 0.4pt
\kern4pt

\begin{algorithmic}[1]

\Require Medical image \(I\); encoder \(E(\cdot)\); projector \(M(\cdot)\); compression ratio \(r\)
\Ensure Compressed visual tokens \(X^{*}\)

\State \(X\leftarrow M(E(I))=\{x_i\}_{i=1}^{N}\)

\State\textcolor{Green}{\textit{// Step 1: Semantic-Neighborhood Grouping}}
\State Construct adjacency graph \(\mathcal{G}=(\mathcal{V},\mathcal{E})\)
\For{each \(e=(u,v)\in\mathcal{E}\)}
    \State \(a_e\leftarrow(\hat{x}_u^{\mathsf{T}}\hat{x}_v+1)/2\)
    \State \(c_e\leftarrow\sqrt{m_um_v}\)
    \State \(g_e\leftarrow\alpha a_e+(1-\alpha)c_e\)
\EndFor
\State \(\mathcal{S}\leftarrow\operatorname{Sort}(\mathcal{E},g_e)\)

\State\textcolor{Green}{\textit{// Step 2: Progressive Group Merging}}
\State \(K\leftarrow\lfloor N(1-r)\rfloor\)
\State \(\mathcal{P}\leftarrow\{\{x_i\}\}_{i=1}^{N}\)

\For{each \(e_{(j)}=(u,v)\in\mathcal{S}\)}
    \If{\(|G_u|+|G_v|\leq S_{\max}\)}
        \State \(G_{uv}\leftarrow G_u\cup G_v\)
    \EndIf
\EndFor

\While{\(|\mathcal{P}|>K\)}
    \State Rescan \(\mathcal{S}\) and merge valid groups
\EndWhile

\State \(\mathcal{P}^{*}\leftarrow\{G_k^{*}\}_{k=1}^{K}\)

\State\textcolor{Green}{\textit{// Step 3: Representative Token Selection}}
\For{each \(G_k^{*}\in\mathcal{P}^{*}\)}
    \State \(C_i\leftarrow(q_i+1)/2\)
    \State \(R_i\leftarrow(1-\hat{x}_i^{\mathsf{T}}p)/2\)
    \State \(h_i\leftarrow\beta C_i+(1-\beta)R_i\)
    \State \(x_k^{*}\leftarrow\arg\max_{x_i\in G_k^{*}}h_i\)
\EndFor

\State \(X^{*}\leftarrow\{x_k^{*}\}_{k=1}^{K}\)

\end{algorithmic}

\kern3pt
\hrule height 1pt

\end{minipage}
\end{wrapfigure}

\subsection{Representative Token Selection}

Given the token partition \(\mathcal{P}^{*}=\{G_k^{*}\}_{k=1}^{K}\), we select one representative token from each group to preserve major visual information while reducing redundancy. For each candidate token \(x_i\) within a group \(G_k^{*}\), we first define the \textit{local centrality score} as:
\begin{equation}
q_i=\frac{1}{|G_k^{*}|}\sum_{x_j\in G_k^{*}}\hat{x}_i^{\mathsf{T}}\hat{x}_j,\quad
C_i=\frac{q_i+1}{2},
\label{eq8}
\end{equation}
where \(q_i\) denotes the average cosine similarity between token \(x_i\) and all tokens within the same group, and \(C_i\) denotes the normalized local centrality score. A higher \(C_i\) indicates that the token exhibits stronger consistency with other tokens in the group, making it more representative of the overall visual information within the group.

However, relying on local centrality may overlook tokens that deviate from the global pattern but contain complementary information. Therefore, we define the \textit{global deviation score} as:
\begin{equation}
R_i=\frac{1-\hat{x}_i^{\mathsf{T}}p}{2},
\label{eq9}
\end{equation}
where \(p\) denotes the global visual prototype computed from all normalized visual tokens. A higher \(R_i\) indicates that the token deviates more from the global visual pattern, potentially containing complementary local visual information.

Finally, we combine the two scores to obtain the \textit{representative selection score}:
\begin{equation}
h_i=\beta C_i+(1-\beta)R_i,
\label{eq10}
\end{equation}
where \(\beta\) is a weighting coefficient that balances the two scores. For each token group \(G_k^{*}\), we select the token with the highest \(h_i\) as the representative token:
\begin{equation}
x_k^{*}=\arg\max_{x_i\in G_k^{*}} h_i.
\label{eq11}
\end{equation}
Finally, each group retains one original visual token. This process directly preserves original visual tokens without generating new feature representations, reducing token numbers while maintaining representative and complementary visual information.

\section{Experiments}

\begin{table*}[t]
\fontsize{8}{13}\selectfont
\renewcommand{\arraystretch}{0.75}
\setlength{\tabcolsep}{3pt}
\centering

\caption{\textbf{Performance comparison of baselines on Lingshu-7B at different compression ratios.}
{\color{blue!30}Blue} denotes general compression methods, {\color{red!30}Red} denotes medical compression methods. \textbf{\%} represents the performance retention rate. Best results for each ratio are highlighted in \textbf{bold black font}.}

\vspace{5pt}

\begin{tabular}{lcccccc|c|c}
\toprule[1.5pt]

\textbf{Method}
& \textbf{PMC-VQA}
& \textbf{PathVQA}
& \textbf{SLAKE}
& \textbf{VQA-RAD}
& \textbf{MMMU-Med}
& \textbf{MedXQA}
& \textbf{Avg.}
& \textbf{\%} \\

\midrule

\textcolor{gray}{Lingshu-7B}
& \textcolor{gray}{63.0}
& \textcolor{gray}{57.1}
& \textcolor{gray}{77.0}
& \textcolor{gray}{53.2}
& \textcolor{gray}{54.8}
& \textcolor{gray}{26.5}
& \textcolor{gray}{55.3}
& \textcolor{gray}{100.0\%} \\

\rowcolor{gray!15}
& \multicolumn{8}{c}{
\hspace{-3.2cm}
\emph{Visual token compression ratio ({\color{green!40!black}$\downarrow 50\%$})}}
\\

\rowcolor{blue!3}
FastV {\tiny\textcolor{gray}{[ECCV24]}}
&61.3&55.7&74.1&50.6&49.7&25.7&52.8&95.5\%\\

\rowcolor{blue!3}
SparseVLM {\tiny\textcolor{gray}{[ICML25]}}
&61.2&54.3&74.7&52.8&51.3&\textbf{26.4}&53.5&96.7\%\\

\rowcolor{blue!3}
ToMe {\tiny\textcolor{gray}{[ICLR23]}}
&60.7&56.2&75.7&52.1&51.0&26.2&53.6&97.0\%\\

\rowcolor{blue!3}
LLaVA-PruMerge {\tiny\textcolor{gray}{[ICCV25]}}
&56.9&54.6&70.1&52.8&49.0&25.8&51.5&93.2\%\\

\rowcolor{blue!3}
DART {\tiny\textcolor{gray}{[EMNLP25]}}
&60.8&\textbf{57.0}&76.1&51.2&51.3&\textbf{26.4}&53.8&97.3\%\\

\rowcolor{blue!3}
DivPrune {\tiny\textcolor{gray}{[CVPR25]}}
&\textbf{62.1}&55.9&75.8&52.6&52.3&26.0&54.1&97.8\%\\

\rowcolor{red!3}
MedPruner {\tiny\textcolor{gray}{[MICCAI26]}}
&61.2&55.1&\textbf{76.4}&52.8&\textbf{52.5}&25.6&53.9&97.5\%\\

\rowcolor{red!3}
CARVE {\tiny\textcolor{gray}{[Arxiv26]}}
&60.5&54.7&75.6&53.0&50.9&26.2&53.5&96.7\%\\

\rowcolor{green!3}
MedScissor
&61.8&56.5&76.0&\textbf{54.3}&52.4&26.2&\textbf{54.5}&\textbf{98.6\%}\\

\rowcolor{gray!15}
& \multicolumn{8}{c}{
\hspace{-3.2cm}
\emph{Visual token compression ratio ({\color{green!40!black}$\downarrow 70\%$})}}
\\

\rowcolor{blue!3}
FastV {\tiny\textcolor{gray}{[ECCV24]}}
&59.4&54.3&69.2&47.2&46.6&25.8&50.4&91.2\%\\

\rowcolor{blue!3}
SparseVLM {\tiny\textcolor{gray}{[ICML25]}}
&58.5&53.1&73.3&53.0&50.4&25.3&52.3&94.5\%\\

\rowcolor{blue!3}
ToMe {\tiny\textcolor{gray}{[ICLR23]}}
&58.0&55.5&74.4&52.6&49.5&25.5&52.6&95.1\%\\

\rowcolor{blue!3}
LLaVA-PruMerge {\tiny\textcolor{gray}{[ICCV25]}}
&55.5&54.0&67.6&\textbf{53.7}&47.8&25.1&50.6&91.5\%\\

\rowcolor{blue!3}
DART {\tiny\textcolor{gray}{[EMNLP25]}}
&58.2&55.8&75.2&51.7&49.1&\textbf{26.1}&52.7&95.2\%\\

\rowcolor{blue!3}
DivPrune {\tiny\textcolor{gray}{[CVPR25]}}
&59.8&55.3&73.6&51.7&50.1&25.6&52.7&95.3\%\\

\rowcolor{red!3}
MedPruner {\tiny\textcolor{gray}{[MICCAI26]}}
&59.8&54.2&74.6&51.2&50.4&24.9&52.5&94.9\%\\

\rowcolor{red!3}
CARVE {\tiny\textcolor{gray}{[Arxiv26]}}
&58.7&54.7&73.9&49.2&50.1&25.3&52.0&94.0\%\\

\rowcolor{green!3}
MedScissor
&\textbf{59.9}&\textbf{56.2}&\textbf{75.3}&53.4&\textbf{50.5}&25.7&\textbf{53.5}&\textbf{96.7\%}\\

\midrule

\rowcolor{gray!15}
& \multicolumn{8}{c}{
\hspace{-3.2cm}
\emph{Visual token compression ratio ({\color{green!40!black}$\downarrow 90\%$})}}
\\

\rowcolor{blue!3}
FastV {\tiny\textcolor{gray}{[ECCV24]}}
&49.8&44.9&55.4&42.6&43.2&24.6&43.4&78.5\%\\

\rowcolor{blue!3}
SparseVLM {\tiny\textcolor{gray}{[ICML25]}}
&54.4&51.3&65.6&49.5&\textbf{47.5}&25.0&48.9&88.4\%\\

\rowcolor{blue!3}
ToMe {\tiny\textcolor{gray}{[ICLR23]}}
&55.6&53.1&\textbf{71.0}&50.8&47.4&24.8&50.4&91.2\%\\

\rowcolor{blue!3}
LLaVA-PruMerge {\tiny\textcolor{gray}{[ICCV25]}}
&52.1&52.2&63.6&50.8&46.4&25.3&48.4&87.5\%\\

\rowcolor{blue!3}
DART {\tiny\textcolor{gray}{[EMNLP25]}}
&52.3&\textbf{53.7}&69.3&51.2&47.4&25.4&49.9&90.2\%\\

\rowcolor{blue!3}
DivPrune {\tiny\textcolor{gray}{[CVPR25]}}
&54.9&53.3&69.0&49.0&47.1&24.9&49.7&89.8\%\\

\rowcolor{red!3}
MedPruner {\tiny\textcolor{gray}{[MICCAI26]}}
&55.6&52.5&70.1&47.0&46.9&24.3&49.4&89.3\%\\

\rowcolor{red!3}
CARVE {\tiny\textcolor{gray}{[Arxiv26]}}
&53.4&53.1&68.4&47.7&46.7&24.6&49.0&88.5\%\\

\rowcolor{green!3}
MedScissor
&\textbf{57.2}&52.7&70.8&\textbf{52.1}&47.4&\textbf{25.6}&\textbf{51.0}&\textbf{92.2\%}\\

\bottomrule[1.5pt]

\end{tabular}

\label{table1}
\vspace{-10pt}

\end{table*}

\subsection{Experimental Setup}

\textbf{Baselines.} We select FastV \citep{FastV2024} and SparseVLM \citep{SparseVLM2024} as representative attention-based methods, ToMe \citep{ToMe2022} and LLaVA-PruMerge \citep{LLaVA-Prumerge2025} as similarity-based token merging methods, and DART \citep{DART2025} and DivPrune \citep{DivPrune2025} as diversity-based pruning methods. Additionally, we compare with medical visual token compression methods, including MedPruner \citep{MedPruner2026} and CARVE \citep{CARVE2026}. More details on these methods are provided in Appendix~\ref{appendixa.1}.

\textbf{Datasets.} For 2D medical imaging scenarios, we select six medical visual question answering benchmarks, including PMC-VQA \citep{PMC-VQA2023}, PathVQA \citep{PathVQA2020}, SLAKE \citep{SLAKE2021}, VQA-RAD \citep{VQA-RAD2018}, MMMU-Med \citep{MMMU-Med2024}, and MedXpertQA-MM \citep{MedXpertQA-MM2025}, covering multimodal medical image understanding, pathology analysis, radiology question answering, and medical reasoning. For 3D medical imaging scenarios, we select two benchmarks, M3D-VQA \citep{M3D-VQA2024} and 3D-RAD \citep{3D-RAD2026}, covering 3D volume understanding and radiology diagnostic reasoning. More details are provided in Appendix~\ref{appendixa.2}.

\textbf{Implementation Details.} All experiments are conducted on a server with 8 NVIDIA A100 (80GB) GPUs. For 2D medical imaging scenarios, we select Lingshu-7B \citep{Lingshu2026} as the base model, while Hulu-Med-7B \citep{Hulu-Med2025} is used for 3D medical imaging scenarios. The key hyperparameters are set as follows: \(\alpha=0.5\), \(\beta=0.7\), and \(S_{\max}=\gamma/(1-r)\). All experimental results are averaged over three runs. More details are provided in Appendix~\ref{appendixa.3}.

\subsection{Main Results}
\vspace{-5pt}

\begin{table*}[t]
\fontsize{8}{13}\selectfont
\renewcommand{\arraystretch}{0.75}
\setlength{\tabcolsep}{8pt}
\centering

\caption{\textbf{Performance comparison of baselines on Hulu-Med-7B at different compression ratios.}
{\color{blue!30}Blue} denotes general compression methods, {\color{red!30}Red} denotes medical compression methods. \textbf{\%} represents the performance retention rate. Best results for each ratio are highlighted in \textbf{bold black font}.}

\vspace{5pt}

\begin{tabular}{lcccc|c|c}
\toprule[1.5pt]

\multirow{2}{*}{\textbf{Method}}
& \multicolumn{1}{c}{\textbf{M3D-VQA}}
& \multicolumn{3}{c|}{\textbf{3D-RAD}}
& \multirow{2}{*}{\textbf{Avg.}}
& \multirow{2}{*}{\textbf{\%}}
\\

\cmidrule(lr){2-2}
\cmidrule(lr){3-5}

&
\textbf{All}
& \textbf{Open}
& \textbf{Close}
& \textbf{All}
&
&
\\

\midrule

\textcolor{gray}{Hulu-Med-7B}
& \textcolor{gray}{81.7}
& \textcolor{gray}{25.0}
& \textcolor{gray}{79.0}
& \textcolor{gray}{71.5}
& \textcolor{gray}{76.6}
& \textcolor{gray}{100.0\%}
\\

\rowcolor{gray!15}
& \multicolumn{6}{c}{
\hspace{-3.5cm}
\emph{Visual token compression ratio ({\color{green!40!black}$\downarrow 50\%$})}}
\\

\rowcolor{blue!3}
FastV {\tiny\textcolor{gray}{[ECCV24]}}
& 80.8 & 24.0 & 78.3 & 70.8 & 75.8 & 99.0\%
\\

\rowcolor{blue!3}
SparseVLM {\tiny\textcolor{gray}{[ICML25]}}
& 80.9 & 24.0 & 78.4 & 70.9 & 75.9 & 99.1\%
\\

\rowcolor{blue!3}
ToMe {\tiny\textcolor{gray}{[ICLR23]}}
& 80.8 & 24.1 & 78.4 & 70.9 & 75.9 & 99.1\%
\\

\rowcolor{blue!3}
LLaVA-PruMerge {\tiny\textcolor{gray}{[ICCV25]}}
& 80.8 & 24.0 & 78.4 & 70.9 & 75.9 & 99.1\%
\\

\rowcolor{blue!3}
DART {\tiny\textcolor{gray}{[EMNLP25]}}
& 80.6 & 23.9 & 78.4 & 70.8 & 75.7 & 98.8\%
\\

\rowcolor{blue!3}
DivPrune {\tiny\textcolor{gray}{[CVPR25]}}
& 80.7 & 23.6 & 78.1 & 70.5 & 75.6 & 98.7\%
\\

\rowcolor{red!3}
MedPruner {\tiny\textcolor{gray}{[MICCAI26]}}
& 81.0 & 24.0 & 78.6 & \textbf{71.1} & \textbf{76.1} & \textbf{99.3\%}
\\

\rowcolor{red!3}
CARVE {\tiny\textcolor{gray}{[Arxiv26]}}
& 81.0 & 24.0 & 78.6 & 71.0 & 76.0 & 99.2\%
\\

\rowcolor{green!3}
MedScissor
& \textbf{81.1} & 24.1 & 78.7 & \textbf{71.1} & \textbf{76.1} & \textbf{99.3\%}
\\

\midrule

\rowcolor{gray!15}
& \multicolumn{6}{c}{
\hspace{-3.5cm}
\emph{Visual token compression ratio ({\color{green!40!black}$\downarrow 70\%$})}}
\\

\rowcolor{blue!3}
FastV {\tiny\textcolor{gray}{[ECCV24]}}
& 79.7 & 23.1 & 78.2 & 70.5 & 75.1 & 98.0\%
\\

\rowcolor{blue!3}
SparseVLM {\tiny\textcolor{gray}{[ICML25]}}
& 79.8 & 23.1 & 78.2 & 70.6 & 75.2 & 98.2\%
\\

\rowcolor{blue!3}
ToMe {\tiny\textcolor{gray}{[ICLR23]}}
& 79.8 & 23.7 & 77.7 & 70.3 & 75.1 & 98.0\%
\\

\rowcolor{blue!3}
LLaVA-PruMerge {\tiny\textcolor{gray}{[ICCV25]}}
& 80.3 & 23.7 & 78.3 & 70.8 & 75.6 & 98.6\%
\\

\rowcolor{blue!3}
DART {\tiny\textcolor{gray}{[EMNLP25]}}
& 80.0 & 23.1 & 78.3 & 70.7 & 75.4 & 98.4\%
\\

\rowcolor{blue!3}
DivPrune {\tiny\textcolor{gray}{[CVPR25]}}
& 79.6 & 23.3 & 77.3 & 69.8 & 74.7 & 97.5\%
\\

\rowcolor{red!3}
MedPruner {\tiny\textcolor{gray}{[MICCAI26]}}
& \textbf{80.7} & 24.5 & 78.4 & \textbf{71.0} & \textbf{75.9} & \textbf{99.1\%}
\\

\rowcolor{red!3}
CARVE {\tiny\textcolor{gray}{[Arxiv26]}}
& 80.5 & 24.4 & 78.3 & 70.9 & 75.7 & 98.8\%
\\

\rowcolor{green!3}
MedScissor
& 80.6 & 24.5 & 78.4 & 70.9 & 75.8 & 99.0\%
\\

\midrule

\rowcolor{gray!15}
& \multicolumn{6}{c}{
\hspace{-3.5cm}
\emph{Visual token compression ratio ({\color{green!40!black}$\downarrow 90\%$})}}
\\

\rowcolor{blue!3}
FastV {\tiny\textcolor{gray}{[ECCV24]}}
& 77.9 & 20.7 & 78.3 & 70.3 & 74.2 & 96.9\%
\\

\rowcolor{blue!3}
SparseVLM {\tiny\textcolor{gray}{[ICML25]}}
& 78.0 & 20.8 & 78.3 & 70.4 & 74.2 & 96.9\%
\\

\rowcolor{blue!3}
ToMe {\tiny\textcolor{gray}{[ICLR23]}}
& 78.4 & 23.2 & 77.7 & 70.1 & 74.3 & 97.0\%
\\

\rowcolor{blue!3}
LLaVA-PruMerge {\tiny\textcolor{gray}{[ICCV25]}}
& 78.2 & 22.5 & 78.3 & 70.6 & 74.4 & 97.1\%
\\

\rowcolor{blue!3}
DART {\tiny\textcolor{gray}{[EMNLP25]}}
& 78.0 & 21.0 & 78.4 & 70.4 & 74.2 & 96.9\%
\\

\rowcolor{blue!3}
DivPrune {\tiny\textcolor{gray}{[CVPR25]}}
& 78.3 & 22.3 & 76.1 & 68.7 & 73.5 & 96.0\%
\\

\rowcolor{red!3}
MedPruner {\tiny\textcolor{gray}{[MICCAI26]}}
& 78.5 & 23.6 & 78.2 & 70.6 & 74.6 & 97.4\%
\\

\rowcolor{red!3}
CARVE {\tiny\textcolor{gray}{[Arxiv26]}}
& \textbf{78.6} & 23.6 & 78.2 & \textbf{70.7} & \textbf{74.7} & \textbf{97.5\%}
\\

\rowcolor{green!3}
MedScissor
& 78.5 & 23.5 & 78.1 & 70.6 & 74.6 & 97.4\%
\\

\bottomrule[1.5pt]

\end{tabular}

\label{table2}
\vspace{-15pt}

\end{table*}

\textbf{Performance Comparison on Lingshu-7B.} Table~\ref{table1} presents the performance comparison of various baselines on Lingshu-7B for 2D medical imaging tasks. The results can be summarized in three points: \textbf{(i) Outstanding Performance.} On six 2D medical benchmarks, MedScissor maintains \textbf{98.6\%} of the original performance with \textbf{50\%} token compression. Furthermore, MedScissor achieves higher retention rates than other baselines across compression ratios. \textbf{(ii) Poor Transferability.} General visual token compression methods often struggle when directly applied to medical imaging. For example, FastV achieves only \textbf{78.5\%} performance retention under a \textbf{90\%} token compression ratio, resulting in substantial degradation. \textbf{(iii) Cross-Domain Mismatch.} Token compression methods specifically designed for 3D medical imaging may not generalize well to 2D scenarios. For example, at a \textbf{90\%} token compression ratio, MedPruner and CARVE retain only \textbf{89.3\%} and \textbf{88.5\%} of the original performance, respectively, even lower than general methods such as ToMe and DART.

\textbf{Performance Comparison on Hulu-Med-7B.} Table~\ref{table2} presents the performance comparison of various baselines on Hulu-Med-7B for 3D medical imaging tasks. The experimental results can be summarized in two points: \textbf{(i) Limited performance degradation.} In 3D medical imaging tasks, all methods exhibit minor performance drops under different compression ratios, with small gaps among baselines. This indicates substantial token redundancy in 3D medical images, allowing key task information to be preserved even under aggressive compression. \textbf{(ii) Cross-scenario competitiveness.} On 3D medical imaging tasks, MedScissor achieves comparable performance to MedPruner and CARVE, which are specifically designed for 3D scenarios. Meanwhile, it significantly outperforms these methods on 2D medical imaging tasks, demonstrating stronger cross-scenario generalization.

\begin{table*}[t]
\fontsize{8}{13}\selectfont
\renewcommand{\arraystretch}{0.75}
\setlength{\tabcolsep}{2pt}
\centering

\caption{\textbf{Impact of different Semantic-Neighborhood Grouping strategies under different compression ratios across eight representative medical imaging benchmarks.}}
\vspace{5pt}
\begin{tabular}{lcccccccc|c|c}
\toprule[1.5pt]

\textbf{Method}
& \textbf{PMC-VQA}
& \textbf{PathVQA}
& \textbf{SLAKE}
& \textbf{VQA-RAD}
& \textbf{MMMU-Med}
& \textbf{MedXQA}
& \textbf{M3D-VQA}
& \textbf{3D-RAD}
& \textbf{Avg.}
& \textbf{\%}
\\

\midrule

\textcolor{gray}{Baseline}
& \textcolor{gray}{63.0}
& \textcolor{gray}{57.1}
& \textcolor{gray}{77.0}
& \textcolor{gray}{53.2}
& \textcolor{gray}{54.8}
& \textcolor{gray}{26.5}
& \textcolor{gray}{81.7}
& \textcolor{gray}{71.5}
& \textcolor{gray}{60.6}
& \textcolor{gray}{100.0\%} \\

\rowcolor{gray!15}
& \multicolumn{10}{c}{
\hspace{-1.2cm}
\emph{Visual token compression ratio ({\color{green!40!black}$\downarrow 50\%$})}}
\\

\textit{w/o} \(a_e\)
& 61.6 & \textbf{56.8} & \textbf{76.3} & 53.0 & \textbf{52.4} & \textbf{26.3} & 80.9 & 70.9 & 59.8 & 98.7\% \\

\textit{w/o} \(c_e\)
& 60.8 & 56.5 & 76.2 & 53.9 & 52.2 & 26.2 & 81.0 & 71.0 & 59.7 & 98.5\% \\

\rowcolor{green!5}
\textbf{\textit{Ours}}
&\textbf{61.8}&56.5&76.0&\textbf{54.3}&\textbf{52.4}&26.2&\textbf{81.1} &\textbf{71.1}&\textbf{59.9}&\textbf{98.8\%} \\

\midrule

\rowcolor{gray!15}
& \multicolumn{10}{c}{
\hspace{-1.2cm}
\emph{Visual token compression ratio ({\color{green!40!black}$\downarrow 70\%$})}}
\\

\textit{w/o} \(a_e\)
& 59.6 & \textbf{56.3} & 74.8 & 52.8 & 50.1 & 25.9 & 80.3 & 70.7 & 58.8 & 97.0\% \\

\textit{w/o} \(c_e\)
& 59.4 & 56.4 & 74.9 & 53.2 & \textbf{51.5} & \textbf{26.0} & 80.4 & 70.8 & \textbf{59.1} & \textbf{97.5}\% \\

\rowcolor{green!5}
\textbf{\textit{Ours}}
&\textbf{59.9}&56.2&\textbf{75.3}&\textbf{53.4}&50.5&25.7&\textbf{80.6} &\textbf{70.9} &\textbf{59.1} &\textbf{97.5\%} \\

\midrule

\rowcolor{gray!15}
& \multicolumn{10}{c}{
\hspace{-1.2cm}
\emph{Visual token compression ratio ({\color{green!40!black}$\downarrow 90\%$})}}
\\

\textit{w/o} \(a_e\)
& 55.2 & 52.4 & 69.5 & 52.3 & \textbf{48.0} & 25.5 & 78.5 & 70.2 & 56.5 & 93.2\% \\

\textit{w/o} \(c_e\)
& 56.4 & \textbf{53.2} & 70.6 & \textbf{52.6} & 47.0 & \textbf{25.8} & \textbf{78.6} & 70.5 & 56.8 & 93.7\% \\

\rowcolor{green!5}
\textbf{\textit{Ours}}
&\textbf{57.2}&52.7&\textbf{70.8}&52.1&47.4&25.6&78.5 &\textbf{70.6} &\textbf{56.9} &\textbf{93.9\%} \\

\bottomrule[1.5pt]

\end{tabular}
\label{table3}
\end{table*}

\begin{table*}[t]
\vspace{-15pt}
\fontsize{8}{13}\selectfont
\renewcommand{\arraystretch}{0.75}
\setlength{\tabcolsep}{2pt}
\centering

\caption{\textbf{Impact of different Representative Token Selection strategies under different compression ratios across eight representative medical imaging benchmarks.}}
\vspace{5pt}
\begin{tabular}{lcccccccc|c|c}
\toprule[1.5pt]

\textbf{Method}
& \textbf{PMC-VQA}
& \textbf{PathVQA}
& \textbf{SLAKE}
& \textbf{VQA-RAD}
& \textbf{MMMU-Med}
& \textbf{MedXQA}
& \textbf{M3D-VQA}
& \textbf{3D-RAD}
& \textbf{Avg.}
& \textbf{\%}
\\

\midrule

\textcolor{gray}{Baseline}
& \textcolor{gray}{63.0}
& \textcolor{gray}{57.1}
& \textcolor{gray}{77.0}
& \textcolor{gray}{53.2}
& \textcolor{gray}{54.8}
& \textcolor{gray}{26.5}
& \textcolor{gray}{81.7}
& \textcolor{gray}{71.5}
& \textcolor{gray}{60.6}
& \textcolor{gray}{100.0\%} \\

\rowcolor{gray!15}
& \multicolumn{10}{c}{
\hspace{-1.2cm}
\emph{Visual token compression ratio ({\color{green!40!black}$\downarrow 50\%$})}}
\\

Random
& 60.7 & \textbf{56.5} & 75.7 & 50.8 & 51.0 & 26.2 & 81.0 & \textbf{71.4} & 59.2 & 97.7\% \\

\textit{w/o} \(C_i\)
& \textbf{62.0} & \textbf{56.5} & \textbf{76.0} & 54.1 & 52.2 & 26.1 & 81.0 & 71.0 & \textbf{59.9} & \textbf{98.8}\% \\

\textit{w/o} \(R_i\)
& 60.7 & 55.8 & 75.8 & 53.4 & \textbf{52.5} & \textbf{26.3} & \textbf{81.3} & 71.3 & 59.6 & 98.3\% \\

\rowcolor{green!5}
\textbf{\textit{Ours}}
&61.8&\textbf{56.5}&\textbf{76.0}&\textbf{54.3}&52.4&26.2&81.1 &71.1&\textbf{59.9}&\textbf{98.8\%} \\

\midrule

\rowcolor{gray!15}
& \multicolumn{10}{c}{
\hspace{-1.2cm}
\emph{Visual token compression ratio ({\color{green!40!black}$\downarrow 70\%$})}}
\\

Random
& 58.1 & 55.4 & 74.7 & 51.7 & 49.5 & 25.4 & \textbf{80.7} & \textbf{71.1} & 58.3 & 96.2\% \\

\textit{w/o} \(C_i\)
& \textbf{59.9} & 56.0 & 74.8 & \textbf{54.3} & 49.6 & 25.9 & 80.5 & 70.4 & 58.9 & 97.2\% \\

\textit{w/o}\(R_i\)
& 58.6 & 55.6 & 73.9 & 52.8 & 49.4 & \textbf{26.1} & 80.6 & \textbf{71.1} & 58.5 & 96.6\% \\

\rowcolor{green!5}
\textbf{\textit{Ours}}
&\textbf{59.9}&\textbf{56.2}&\textbf{75.3}&53.4&\textbf{50.5}&25.7&80.6 &70.9 &\textbf{59.1} &\textbf{97.5\%} \\

\midrule

\rowcolor{gray!15}
& \multicolumn{10}{c}{
\hspace{-1.2cm}
\emph{Visual token compression ratio ({\color{green!40!black}$\downarrow 90\%$})}}
\\

Random
& 55.1 & 52.4 & 69.2 & 47.0 & 47.2 & 24.8 & 77.2 & \textbf{70.8} & 55.5 & 91.6\% \\

\textit{w/o} \(C_i\)
& 54.9 & \textbf{53.0} & 69.7 & 51.4 & 47.2 & 25.2 & \textbf{79.0} & 70.6 & 56.4 & 93.1\% \\

\textit{w/o} \(R_i\)
& 55.7 & 52.5 & 68.4 & 49.5 & \textbf{48.6} & 24.4 & 78.4 & 70.7 & 56.0 & 92.4\% \\

\rowcolor{green!5}
\textbf{\textit{Ours}}
&\textbf{57.2}&52.7&\textbf{70.8}&\textbf{52.1}&47.4&\textbf{25.6}&78.5 &70.6 &\textbf{56.9} &\textbf{93.9\%} \\

\bottomrule[1.5pt]

\end{tabular}
\label{table4}
\vspace{-10pt}
\end{table*}

\subsection{Ablation Study}

\subsubsection{MedScissor Ablation Study}

\textbf{Semantic-Neighborhood Grouping.} Table~\ref{table3} shows that, under three compression ratios, our method consistently outperforms two variants: one removes the \textit{semantic similarity score \(a_e\)}, while the other removes the \textit{neighborhood consistency score \(c_e\)}. This demonstrates the effectiveness of jointly modeling semantic similarity and neighborhood consistency for \textit{Semantic-Neighborhood Grouping}.

\textbf{Representative Token Selection.} Table~\ref{table4} shows that, under three compression ratios, our method consistently outperforms three variants: one removes the \textit{local centrality score \(C_i\)}, one removes the \textit{global deviation score \(R_i\)}, and the other randomly selects representative tokens from each group. These results demonstrate the effectiveness of jointly considering local centrality and global deviation for \textit{Representative Token Selection}, preserving diverse visual information effectively.

\subsubsection{Depth Connectivity Analysis}

\begin{table*}[t]
\fontsize{8}{13}\selectfont
\renewcommand{\arraystretch}{0.75}
\setlength{\tabcolsep}{4pt}
\centering

\caption{\textbf{Impact of Depth Connectivity on 3D medical imaging benchmarks.}}
\vspace{5pt}
\begin{tabular}{lccc|ccc}
\toprule[1.5pt]

\textbf{Method}
& \multicolumn{3}{c|}{\textbf{M3D-VQA}}
& \multicolumn{3}{c}{\textbf{3D-RAD}}
\\

\cmidrule{2-7}
\textbf{Compression Ratio}
& {\color{green!40!black}$\downarrow 50\%$}
& {\color{green!40!black}$\downarrow 70\%$}
& {\color{green!40!black}$\downarrow 90\%$}
& {\color{green!40!black}$\downarrow 50\%$}
& {\color{green!40!black}$\downarrow 70\%$}
& {\color{green!40!black}$\downarrow 90\%$}
\\

\midrule

\textit{w/o Depth Connectivity}
&80.6
&79.9
&78.1
&70.9
&70.7
&70.1
\\

\rowcolor{green!5}
\textbf{\textit{Ours}}
&\textbf{81.1}
&\textbf{80.6}
&\textbf{78.5}
&\textbf{71.1}
&\textbf{70.9}
&\textbf{70.6}
\\

\bottomrule[1.5pt]

\end{tabular}

\label{table5}
\vspace{-15pt}
\end{table*}

\textbf{Depth Connectivity Analysis.} Table~\ref{table5} shows that our method consistently outperforms the variant without depth-wise connectivity under different compression ratios. For example, under a \textbf{70\%} compression ratio, introducing depth-aware connectivity improves the performance from \textbf{79.9\%} to \textbf{80.6\%} on M3D-VQA and from \textbf{70.7\%} to \textbf{70.9\%} on 3D-RAD. This indicates that extending spatial connectivity from 2D to 3D by incorporating depth-aware connections is important for modeling 3D medical structures and achieving effective visual token compression.

\subsubsection{Inference Efficiency Analysis}

\begin{table*}[h]
\fontsize{8}{13}\selectfont
\renewcommand{\arraystretch}{0.75}
\setlength{\tabcolsep}{4pt}
\centering

\caption{\textbf{Quantitative comparison of inference efficiency metrics: FLOPs (TFLOPs/sample), LLM Prefill Time (ms/sample), Peak KV-Cache (MiB), and Peak GPU-Memory (GiB).}}

\vspace{5pt}

\begin{tabular}{lcccc}
\toprule[1.5pt]

\textbf{Method}
& \textbf{FLOPs ({\color{green!40!black}$\downarrow$})}
& \textbf{LLM Prefill ({\color{green!40!black}$\downarrow$})}
& \textbf{Peak KV-Cache ({\color{green!40!black}$\downarrow$})}
& \textbf{Peak GPU-Memory ({\color{green!40!black}$\downarrow$})}
\\

\midrule

\rowcolor{gray!15}
\multicolumn{5}{l}{
\hspace{4cm}
\emph{2D Medical Imaging Scenarios}}
\\

\textcolor{gray}{Baseline}
& \textcolor{gray}{11.0}
& \textcolor{gray}{76.3}
& \textcolor{gray}{356.6}
& \textcolor{gray}{16.8}
\\

\rowcolor{green!5}
\textbf{MedScissor} ({\color{green!40!black}$\downarrow 50\%$})
& 6.0
& 54.7
& 181.2
& \textbf{16.7}
\\

\rowcolor{green!5}
\textbf{MedScissor} ({\color{green!40!black}$\downarrow 70\%$})
& \textbf{4.0}
& \textbf{50.0}
& \textbf{111.1}
& \textbf{16.7}
\\

\midrule

\rowcolor{gray!15}
\multicolumn{5}{l}{
\hspace{4cm}
\emph{3D Medical Imaging Scenarios}}
\\

\textcolor{gray}{Baseline}
& \textcolor{gray}{37.8}
& \textcolor{gray}{199.7}
& \textcolor{gray}{151.3}
& \textcolor{gray}{16.0}
\\

\rowcolor{green!5}
\textbf{MedScissor} ({\color{green!40!black}$\downarrow 50\%$})
& 18.8
& 105.9
& 80.5
& 15.5
\\

\rowcolor{green!5}
\textbf{MedScissor} ({\color{green!40!black}$\downarrow 70\%$})
& \textbf{11.6}
& \textbf{95.8}
& \textbf{52.1}
& \textbf{15.3}
\\

\bottomrule[1.5pt]

\end{tabular}

\label{table6}
\vspace{5pt}
\end{table*}

\begin{figure*}[h]
\vspace{10pt}
  \centering  
  \includegraphics[width=\textwidth]{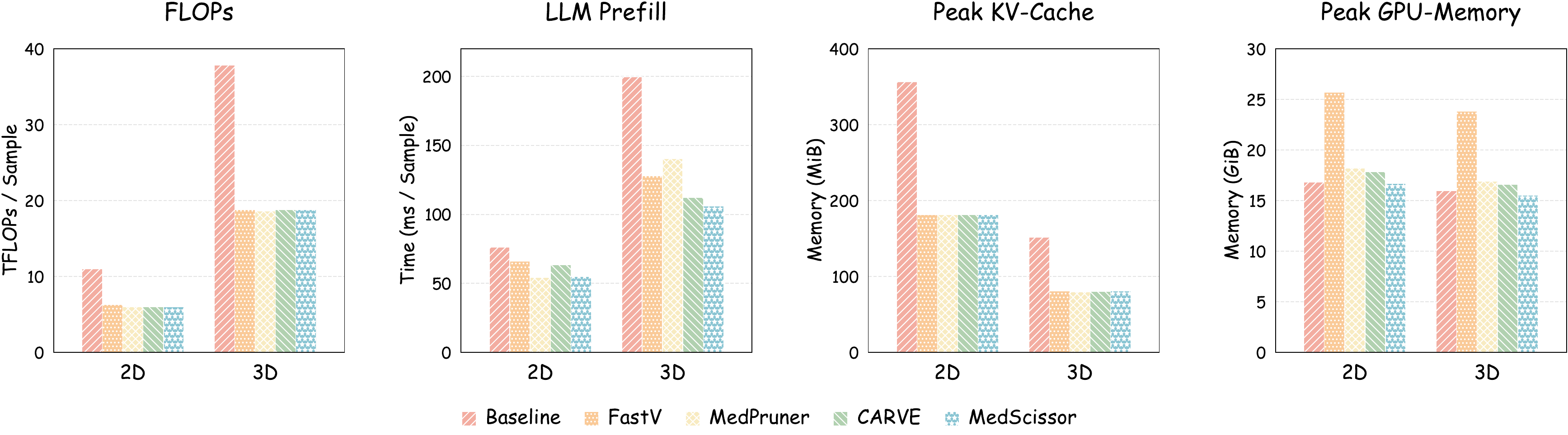}  
  \vspace{-20pt} 
  \caption{\textbf{Inference efficiency comparison among different baselines with 50\% compression.}}
  \label{Fig3}
  \vspace{6pt}
\end{figure*}

Table~\ref{table6} and Figure~\ref{Fig3} compare the inference efficiency of MedScissor with different baselines, from which we draw two key observations: \textbf{(i) Excellent Efficiency Performance.} MedScissor achieves superior inference efficiency across diverse medical imaging scenarios. It reduces visual tokens by \textbf{50\%} and \textbf{70\%}, achieving \textbf{1.4$\times$} and \textbf{2.1$\times$} prefill speedups with \textbf{49.2\%} and \textbf{65.6\%} reductions in KV cache usage, respectively. \textbf{(ii) Better Deployment Compatibility.} MedScissor achieves comparable or superior performance across four inference efficiency metrics compared with other baselines. Unlike pruning methods such as FastV that rely on internal LLM attention signals, which are difficult to integrate with FlashAttention and may introduce higher GPU Memory overhead, MedScissor directly compresses visual tokens after the MLP layer, enabling easier deployment.

For more ablation studies, including \textbf{\textit{comprehensive inference efficiency analysis}}, \textbf{\textit{parameter sensitivity analysis}}, \textbf{\textit{additional accuracy evaluation}}, and \textbf{\textit{case study}}, please refer to Appendices~\ref{appendixb}-\ref{appendixe}.

\section{Conclusion}

We propose MedScissor, a general and efficient medical visual token compression framework for medical vision-language models. Extensive experiments demonstrate the effectiveness of MedScissor across diverse medical imaging scenarios. On six representative 2D and two representative 3D medical imaging benchmarks, MedScissor reduces the number of visual tokens by 50\% and 70\% while retaining 98.6\% and 99.0\% of the original performance, achieving 1.4$\times$ and 2.1$\times$ prefill speedups with 49.2\% and 65.6\% reductions in KV cache usage, respectively.

\subsection*{AI use statement}

In this work, we used generative AI tools solely to assist with grammar polishing during the writing process. We did not use generative AI tools for research design, experimental analysis, interpretation of results, or the generation of the core contributions of this work. All AI-assisted content has been carefully reviewed and verified by the authors. We take full responsibility for the content of this work, including the text, research claims, and any artifacts produced with the assistance of generative AI.

\subsection*{Reproducibility statement}

We are committed to ensuring the openness and reproducibility of this work. The complete experimental code is provided in the appendix, together with detailed reproduction guidelines to facilitate the verification and replication of our results. 

\bibliography{iclr2027_conference}
\bibliographystyle{iclr2027_conference}

%%%%%%%%%%%%%%%%%%%%%%%%%%%%%%%%%%%%%%%%%%%%%%%%%%%%%%%%%%%%

\clearpage
\appendix
\addtocontents{toc}{\protect\appendixTOCstart}
\renewcommand{\contentsname}{Appendix}

\begingroup
\setcounter{tocdepth}{2}
\makeatletter

\let\oldl@subsection\l@subsection
\renewcommand{\l@subsection}[2]{%
  \vspace{0.3ex}
  \oldl@subsection{#1}{#2}%
}

\makeatother
\tableofcontents
\endgroup

\section{Other Experimental Details}

\subsection{Baselines}
\label{appendixa.1}

\textbf{FastV.} FastV \citep{FastV2024} is a training-free visual token pruning method based on the observation that visual-token attention becomes highly concentrated after the early layers of a large vision-language model. It processes the complete multimodal sequence before a selected LLM layer, ranks visual tokens according to their average received attention, and removes low-scoring tokens from all subsequent layers. This directly reduces the computational cost of both self-attention and feed-forward operations in the deeper LLM layers.

\textbf{SparseVLM.} SparseVLM \citep{SparseVLM2024} is a training-free, text-aware visual token sparsification method. It first identifies text tokens that are relevant to the visual input and then uses the self-attention matrix to estimate the importance of each visual token. Visual tokens are progressively reduced across LLM layers, while a rank-based strategy dynamically determines the sparsification ratio at each layer. A token-recycling mechanism further compresses information from discarded tokens into compact representations to alleviate information loss.

\textbf{ToMe.} ToMe \citep{ToMe2022} reduces computation by merging similar tokens instead of directly discarding them. At each selected transformer layer, tokens are divided into two sets and matched using a lightweight bipartite soft-matching procedure based on feature similarity. The most similar token pairs are merged through size-aware weighted averaging, and this process is applied progressively across layers. Consequently, redundant information is consolidated while the representative content of the original token sequence is retained.

\textbf{LLaVA-PruMerge.} LLaVA-PruMerge \citep{LLaVA-Prumerge2025} performs adaptive visual token reduction through a combination of pruning and merging. It uses the sparse attention between the visual encoder's class token and spatial tokens, together with an interquartile-range outlier criterion, to adaptively identify informative visual tokens. The remaining tokens are assigned to nearby selected tokens according to feature similarity and merged using weighted averaging. 

\textbf{DART.} DART \citep{DART2025} is a training-free duplication-aware token pruning method that argues token redundancy is a more reliable pruning criterion than conventional importance scores. It selects a small subset of visual tokens as pivots and measures the duplication of every remaining token with respect to these pivots. Tokens that are highly similar to the pivots are considered redundant, whereas tokens with low duplication are preferentially retained. This preserves diverse visual evidence while supporting regular dense attention computation after pruning.

\textbf{DivPrune.} DivPrune \citep{DivPrune2025} formulates visual token pruning as a Max-Min Diversity Problem. Given a target token budget, it selects a subset of visual tokens that maximizes the minimum pairwise distance among the retained tokens. The resulting subset therefore provides broad coverage of the original visual representation while avoiding repeated or highly similar features. DivPrune is training-free and does not require calibration data or additional model parameters.

\textbf{MedPruner.} MedPruner \citep{MedPruner2026} is a training-free hierarchical pruning framework designed for volumetric medical image understanding. It first applies inter-slice anchor-based filtering to remove anatomically redundant slices according to their relationship with representative anchor slices. It then performs Dynamic Information Nucleus Selection within the retained slices, using cumulative attention mass to adaptively determine how many visual tokens should be preserved. This hierarchical design addresses both slice-level redundancy and heterogeneous token-level information density.

\textbf{CARVE.} CARVE \citep{CARVE2026} is a training-free, budget-constrained visual token reduction framework for slice-based 3D medical volumes. It partitions the depth axis into coherent windows and allocates the global token budget non-uniformly according to normalized cross-slice evidence. Within each window, CARVE constructs spatial anchors from representative slices, retrieves locally varying evidence from the volume, and merges the remaining eligible tokens into nearby anchors.

\subsection{Datasets}
\label{appendixa.2}

\textbf{PMC-VQA.} PMC-VQA \citep{PMC-VQA2023} is a large-scale medical visual question answering benchmark constructed from the PubMed Central Open Access subset. Its scalable generation and filtering pipeline converts biomedical image--caption pairs into question--answer pairs covering diverse diseases, anatomical regions, and medical imaging modalities, with radiological images accounting for a large proportion. It also provides a manually verified test set for evaluating medical visual understanding and knowledge-intensive reasoning.

\textbf{PathVQA.} PathVQA \citep{PathVQA2020} is a visual question answering benchmark developed specifically for pathology, with images collected from pathology textbooks and digital libraries. It is constructed through a semi-automatic pipeline that extracts images and captions, generates questions from textual information, and manually verifies the resulting questions. PathVQA evaluates pathological structure recognition and the integration of visual evidence with pathology knowledge.

\textbf{SLAKE.} SLAKE \citep{SLAKE2021} is a semantically labeled and knowledge-enhanced medical visual question answering benchmark containing bilingual English--Chinese question--answer pairs. Its images span multiple radiological modalities, anatomical regions, and diseases, while its questions include both open-ended and closed-ended forms. It further provides physician-annotated semantic labels and a structured medical knowledge base to support visual recognition, medical knowledge reasoning, and cross-modal semantic understanding.

\textbf{VQA-RAD.} VQA-RAD \citep{VQA-RAD2018} is a manually constructed radiology visual question answering benchmark with images sampled from MedPix, covering the head, chest, and abdomen across modalities such as X-ray, CT, and MRI. Its questions are naturally formulated and validated by clinicians and include both open-ended and closed-ended forms. It evaluates clinically relevant recognition, localization, abnormality identification, and radiological reasoning.

\textbf{MMMU-Med.} MMMU-Med \citep{MMMU-Med2024} denotes the Health and Medicine portion of the MMMU benchmark for college-level multimodal understanding and deliberate reasoning. It covers Basic Medical Science, Clinical Medicine, Diagnostics and Laboratory Medicine, Pharmacy, and Public Health, with heterogeneous visual materials including radiological scans, clinical photographs, diagrams, charts, and tables. The benchmark requires models to combine fine-grained visual perception with domain-specific medical knowledge and multi-step reasoning.

\textbf{MedXpertQA-MM.} MedXpertQA-MM \citep{MedXpertQA-MM2025} is the multimodal subset of MedXpertQA, designed to evaluate expert-level medical understanding and reasoning across medical specialties and body systems. Each question may combine medical images with patient histories, examination findings, and clinical evidence. Compared with caption-derived medical VQA benchmarks, it emphasizes realistic diagnostic integration, difficult medical decisions, and multi-step clinical reasoning.

\textbf{M3D-VQA.} M3D-VQA \citep{M3D-VQA2024} is the visual question answering component of M3D-Data, a multimodal benchmark for 3D medical image analysis. Its questions are derived from 3D medical volumes and diagnostic reports and cover imaging plane, acquisition phase, organ, abnormality, and anatomical location. It supports both open-ended and closed-ended evaluation, requiring models to interpret volumetric anatomy and pathology rather than relying on individual 2D slices.

\textbf{3D-RAD.} 3D-RAD \citep{3D-RAD2026} is a large-scale radiology visual question answering benchmark built from 3D CT examinations. It defines six complementary tasks, including anomaly detection, image observation, medical computation, existence detection, static temporal diagnosis, and longitudinal temporal diagnosis. The benchmark contains both open-ended and closed-ended questions and evaluates spatial, computational, and multi-temporal clinical reasoning.

\subsection{Additional Implementation Details}
\label{appendixa.3}

For Lingshu-7B and the six 2D medical imaging benchmarks, we follow the evaluation settings of the corresponding original papers \citep{Lingshu2026}. For Hulu-Med-7B and the two 3D medical imaging benchmarks, we likewise follow the original evaluation protocols \citep{Hulu-Med2025} and uniformly sample 32 slices along the depth dimension from each 3D medical image for testing.

\section{Comprehensive Inference Efficiency Analysis}
\label{appendixb}

\begin{table*}[h]
\fontsize{8}{13}\selectfont
\renewcommand{\arraystretch}{0.8}
\setlength{\tabcolsep}{4pt}
\centering

\caption{\textbf{Inference efficiency analysis with 50\% compression: FLOPs (TFLOPs/sample), LLM Prefill Time (ms/sample), Peak KV-Cache (MiB), and Peak GPU-Memory (GiB).}}
\vspace{5pt}
\begin{tabular}{lcccc}
\toprule[1.5pt]

\textbf{Method}
& \textbf{FLOPs ({\color{green!40!black}$\downarrow$})}
& \textbf{LLM Prefill ({\color{green!40!black}$\downarrow$})}
& \textbf{Peak KV-Cache ({\color{green!40!black}$\downarrow$})}
& \textbf{Peak GPU-Memory ({\color{green!40!black}$\downarrow$})}
\\

\midrule

\textcolor{gray}{Baseline}
& \textcolor{gray}{17.7}
& \textcolor{gray}{107.1}
& \textcolor{gray}{305.3}
& \textcolor{gray}{16.6}
\\

\midrule

FastV {\tiny\textcolor{gray}{[ECCV24]}}
& 9.4 & 81.4 & 156.3 & 25.2
\\

SparseVLM {\tiny\textcolor{gray}{[ICML25]}}
& 11.0 & 85.3 & 156.0 & 28.3
\\

ToMe {\tiny\textcolor{gray}{[ICLR23]}}
& 9.2 & 71.9 & 156.1 & \textbf{16.4}
\\

LLaVA-PruMerge {\tiny\textcolor{gray}{[ICCV25]}}
& 9.6 & 72.5 & 156.1 & 17.2
\\

DART {\tiny\textcolor{gray}{[EMNLP25]}}
& 9.7 & 75.6 & 156.0 & 16.5
\\

DivPrune {\tiny\textcolor{gray}{[CVPR25]}}
& 9.2 & 74.8 & 156.1 & \textbf{16.4}
\\

MedPruner {\tiny\textcolor{gray}{[MICCAI26]}}
& \textbf{9.1} & 75.7 & \textbf{155.8} & 17.9
\\

CARVE {\tiny\textcolor{gray}{[Arxiv26]}}
& 9.2 & 75.7 & 156.1 & 17.5
\\

\rowcolor{green!5}
\textbf{MedScissor}
& 9.2 & \textbf{67.5} & 156.0 & \textbf{16.4}
\\

\bottomrule[1.5pt]

\end{tabular}

\label{table7}
\end{table*}

\begin{table*}[h]
\vspace{8pt}
\fontsize{8}{13}\selectfont
\renewcommand{\arraystretch}{0.8}
\setlength{\tabcolsep}{4pt}
\centering

\caption{\textbf{Inference efficiency analysis with 70\% compression: FLOPs (TFLOPs/sample), LLM Prefill Time (ms/sample), Peak KV-Cache (MiB), and Peak GPU-Memory (GiB).}}
\vspace{5pt}
\begin{tabular}{lcccc}
\toprule[1.5pt]

\textbf{Method}
& \textbf{FLOPs ({\color{green!40!black}$\downarrow$})}
& \textbf{LLM Prefill ({\color{green!40!black}$\downarrow$})}
& \textbf{Peak KV-Cache ({\color{green!40!black}$\downarrow$})}
& \textbf{Peak GPU-Memory ({\color{green!40!black}$\downarrow$})}
\\

\midrule

\textcolor{gray}{Baseline}
& \textcolor{gray}{17.7}
& \textcolor{gray}{107.1}
& \textcolor{gray}{305.3}
& \textcolor{gray}{16.6}
\\

\midrule

FastV {\tiny\textcolor{gray}{[ECCV24]}}
& 6.3 & 74.6 & 96.4 & 24.8
\\

SparseVLM {\tiny\textcolor{gray}{[ICML25]}}
& 7.1 & 74.3 & 96.4 & 27.8
\\

ToMe {\tiny\textcolor{gray}{[ICLR23]}}
& 5.9 & 66.0 & 96.3 & \textbf{16.3}
\\

LLaVA-PruMerge {\tiny\textcolor{gray}{[ICCV25]}}
& 6.2 & 61.2 & 96.3 & 17.2
\\

DART {\tiny\textcolor{gray}{[EMNLP25]}}
& 6.7 & 67.9 & 96.5 & 16.4
\\

DivPrune {\tiny\textcolor{gray}{[CVPR25]}}
& 5.9 & 67.2 & 96.3 & 16.4
\\

MedPruner {\tiny\textcolor{gray}{[MICCAI26]}}
& 5.9 & \textbf{58.8} & 96.2 & 17.8
\\

CARVE {\tiny\textcolor{gray}{[Arxiv26]}}
& \textbf{5.7} & 68.4 & \textbf{95.4} & 17.5
\\

\rowcolor{green!5}
\textbf{MedScissor}
& 5.9 & 61.4 & 96.3 & \textbf{16.3}
\\

\bottomrule[1.5pt]

\end{tabular}

\label{table8}
\vspace{8pt}
\end{table*}

\begin{table*}[h]
\fontsize{8}{13}\selectfont
\renewcommand{\arraystretch}{0.8}
\setlength{\tabcolsep}{4pt}
\centering

\caption{\textbf{Inference efficiency analysis with 90\% compression: FLOPs (TFLOPs/sample), LLM Prefill Time (ms/sample), Peak KV-Cache (MiB), and Peak GPU-Memory (GiB).}}
\vspace{5pt}
\begin{tabular}{lcccc}
\toprule[1.5pt]

\textbf{Method}
& \textbf{FLOPs ({\color{green!40!black}$\downarrow$})}
& \textbf{LLM Prefill ({\color{green!40!black}$\downarrow$})}
& \textbf{Peak KV-Cache ({\color{green!40!black}$\downarrow$})}
& \textbf{Peak GPU-Memory ({\color{green!40!black}$\downarrow$})}
\\

\midrule

\textcolor{gray}{Baseline}
& \textcolor{gray}{17.7}
& \textcolor{gray}{107.1}
& \textcolor{gray}{305.3}
& \textcolor{gray}{16.6}
\\

\midrule

FastV {\tiny\textcolor{gray}{[ECCV24]}}
& 3.2 & 53.2 & 40.3 & 25.1
\\

SparseVLM {\tiny\textcolor{gray}{[ICML25]}}
& 3.3 & 55.3 & 40.1 & 28.1
\\

ToMe {\tiny\textcolor{gray}{[ICLR23]}}
& 2.7 & 48.9 & 40.1 & 16.3
\\

LLaVA-PruMerge {\tiny\textcolor{gray}{[ICCV25]}}
& 2.9 & 50.7 & 40.1 & 17.2
\\

DART {\tiny\textcolor{gray}{[EMNLP25]}}
& 3.7 & 49.5 & 40.4 & 16.4
\\

DivPrune {\tiny\textcolor{gray}{[CVPR25]}}
& 2.7 & 49.6 & 40.1 & 16.3
\\

MedPruner {\tiny\textcolor{gray}{[MICCAI26]}}
& 2.7 & 45.9 & \textbf{40.0} & 17.8
\\

CARVE {\tiny\textcolor{gray}{[Arxiv26]}}
& 2.7 & \textbf{44.1} & 40.1 & 17.5
\\

\rowcolor{green!5}
\textbf{MedScissor}
& \textbf{2.6} & 47.4 & 40.1 & \textbf{16.2}
\\

\bottomrule[1.5pt]

\end{tabular}

\label{table9}
\vspace{-10pt}
\end{table*}

Tables~\ref{table7}--\ref{table9} further provide a comprehensive comparison of inference efficiency between MedScissor and all eight baselines under different compression ratios, covering four metrics: FLOPs, LLM Prefill Time, Peak KV-Cache, and Peak GPU-Memory. Overall, MedScissor achieves the best or near-best inference efficiency across different medical imaging scenarios and compression ratios, effectively reducing visual tokens while lowering computational and memory overhead. More importantly, MedScissor offers better deployment compatibility. FastV and SparseVLM rely on internal LLM attention signals, introducing additional memory overhead and limiting compatibility with efficient attention mechanisms such as FlashAttention. MedPruner and CARVE require internal signals from the vision encoder, while ToMe requires modifications to the vision encoder. In contrast, MedScissor compresses projected visual tokens directly after the MLP layer without accessing internal LLM or vision-encoder signals or modifying the original vision encoder. This enables efficient compression with low additional overhead and easier integration into existing Medical VLMs.

\section{Parameter Sensitivity Analysis}
\label{appendixd}

\begin{figure*}[h]
\centering

\includegraphics[width=\textwidth]{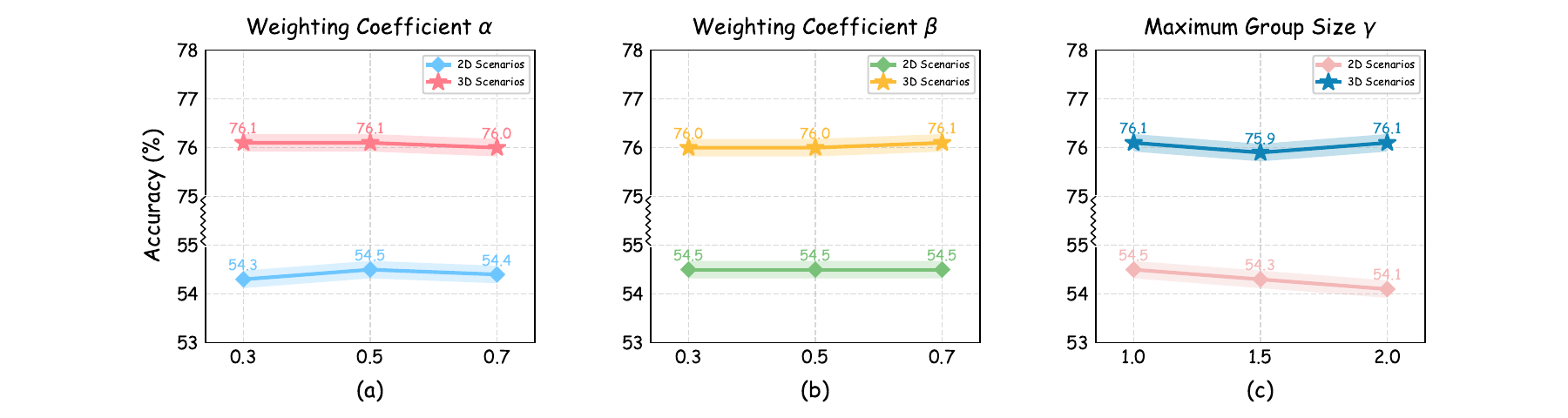}
\vspace{-20pt}
\caption{\textbf{Impact of different parameter values with 50\% compression.}}
\label{Fig4}

\vspace{3pt}

\includegraphics[width=\textwidth]{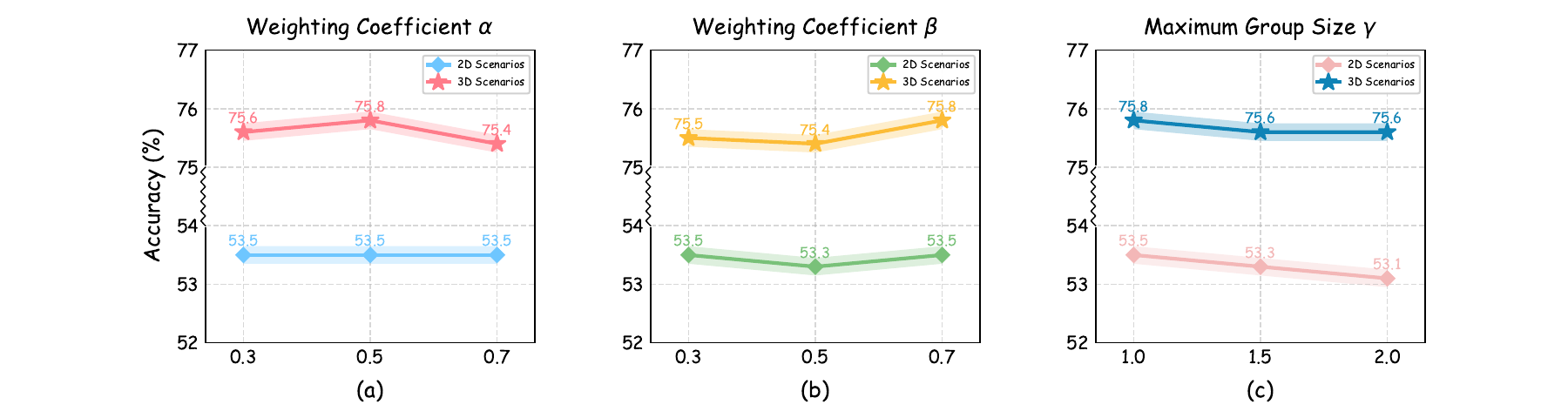}
\vspace{-20pt}
\caption{\textbf{Impact of different parameter values with 70\% compression.}}
\label{Fig5}

\vspace{3pt}

\includegraphics[width=\textwidth]{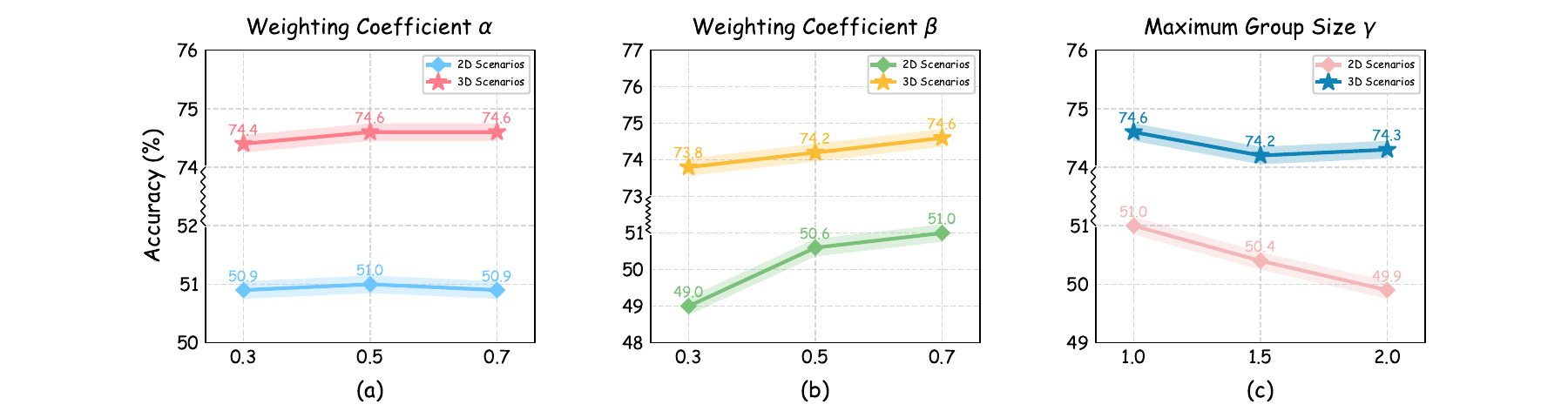}
\vspace{-20pt}
\caption{\textbf{Impact of different parameter values with 90\% compression.}}
\label{Fig6}

\vspace{-15pt}
\end{figure*}

Parameter sensitivity analyses under different compression ratios are presented in Figures~\ref{Fig4}--\ref{Fig6}, where the 2D and 3D results are averaged over six 2D benchmarks and two 3D benchmarks, respectively. Overall, the performance varies only slightly across different parameter settings and compression ratios, indicating that MedScissor is robust to hyperparameter choices and does not require extensive dataset-specific tuning. Based on the overall results across both 2D and 3D scenarios, we finally set \(\alpha=\mathbf{0.5}\), \(\beta=\mathbf{0.7}\), and \(\gamma=\mathbf{1.0}\). Specifically, \(\alpha\) controls the balance between semantic similarity and neighborhood consistency. A smaller \(\alpha\) weakens the contribution of semantic similarity, while a larger \(\alpha\) reduces the effect of neighborhood consistency, making \(\alpha=\mathbf{0.5}\) a balanced choice. The parameter \(\beta\) balances local centrality and global deviation during representative token selection. A smaller \(\beta\) overemphasizes global deviation while weakening within-group representativeness, leading to performance degradation, especially under high compression ratios. Finally, \(\gamma\) controls the maximum group size. A larger \(\gamma\) allows more tokens to concentrate in a few larger groups, which may reduce grouping balance and cause the loss of fine-grained visual information. Therefore, \(\gamma=\mathbf{1.0}\) provides a more balanced grouping strategy across different medical imaging scenarios.

\section{Additional Accuracy Evaluation}
\label{appendixc}

% Requires the longtable package.
\begingroup
\vspace{-10pt}
\fontsize{8}{13}\selectfont
\renewcommand{\arraystretch}{0.75}
\setlength{\tabcolsep}{2.5pt}
\centering

\vspace{5pt}

\captionof{table}{\textbf{Additional accuracy evaluation metrics of baselines on PathVQA at different compression ratios.}
{\color{blue!30}Blue} denotes general compression methods, {\color{red!30}Red} denotes medical compression methods. Best results for each ratio are highlighted in \textbf{bold black font}.}
\vspace{-5pt}
\label{table10}
\addtocounter{table}{-1}

\begin{longtable}{lcc|ccccccc|c}

\toprule[1.5pt]

\textbf{Method}
& \textbf{Open}
& \textbf{Close}
& \textbf{F1}
& \textbf{BLEU-1}
& \textbf{BLEU-2}
& \textbf{BLEU-3}
& \textbf{BLEU-4}
& \textbf{ROUGE-L}
& \textbf{METEOR}
& \textbf{All} \\

\midrule
\endfirsthead

\multicolumn{11}{c}{\tablename\ \thetable{} -- continued from previous page}\\
\toprule[1.5pt]
\textbf{Method}
& \textbf{Open}
& \textbf{Close}
& \textbf{F1}
& \textbf{BLEU-1}
& \textbf{BLEU-2}
& \textbf{BLEU-3}
& \textbf{BLEU-4}
& \textbf{ROUGE-L}
& \textbf{METEOR}
& \textbf{All} \\
\midrule
\endhead

\midrule
\multicolumn{11}{r}{Continued on next page}\\
\endfoot

\bottomrule[1.5pt]
\endlastfoot

\textcolor{gray}{Lingshu-7B}
& \textcolor{gray}{25.9}
& \textcolor{gray}{88.2}
& \textcolor{gray}{30.2}
& \textcolor{gray}{33.4}
& \textcolor{gray}{17.5}
& \textcolor{gray}{13.2}
& \textcolor{gray}{11.2}
& \textcolor{gray}{30.2}
& \textcolor{gray}{17.5}
& \textcolor{gray}{57.1} \\

\rowcolor{gray!15}
& \multicolumn{10}{c}{
\hspace{-3.0cm}
\emph{Visual token compression ratio ({\color{green!40!black}$\downarrow 50\%$})}}
\\

\rowcolor{blue!3}
FastV {\tiny\textcolor{gray}{[ECCV24]}}
& 24.7 & 86.8 & 29.0 & 32.2 & 16.7 & 12.7 & 10.8 & 29.0 & 16.6 & 55.7 \\

\rowcolor{blue!3}
SparseVLM {\tiny\textcolor{gray}{[ICML25]}}
& 21.9 & 86.7 & 26.2 & 29.6 & 16.0 & 12.2 & 10.4 & 26.1 & 15.1 & 54.3 \\

\rowcolor{blue!3}
ToMe {\tiny\textcolor{gray}{[ICLR23]}}
& 24.8 & 87.6 & 29.0 & 32.3 & 17.0 & 12.9 & 10.9 & 29.0 & 16.7 & 56.2 \\

\rowcolor{blue!3}
LLaVA-PruMerge {\tiny\textcolor{gray}{[ICCV25]}}
& 22.4 & 86.8 & 26.6 & 29.8 & 15.8 & 12.0 & 10.3 & 26.6 & 15.2 & 54.6 \\

\rowcolor{blue!3}
DART {\tiny\textcolor{gray}{[EMNLP25]}}
& \textbf{26.4} & 87.6 & \textbf{30.5} & \textbf{33.6} & \textbf{17.2} & \textbf{13.0} & \textbf{10.9} & \textbf{30.4} & \textbf{17.4} & \textbf{57.0} \\

\rowcolor{blue!3}
DivPrune {\tiny\textcolor{gray}{[CVPR25]}}
& 24.5 & 87.2 & 28.8 & 32.0 & 16.9 & 12.8 & 10.8 & 28.8 & 16.6 & 55.9 \\

\rowcolor{red!3}
MedPruner {\tiny\textcolor{gray}{[MICCAI26]}}
& 22.6 & 87.6 & 26.7 & 30.2 & 16.4 & 12.5 & 10.6 & 26.6 & 15.5 & 55.1 \\

\rowcolor{red!3}
CARVE {\tiny\textcolor{gray}{[Arxiv26]}}
& 22.0 & 87.3 & 26.1 & 29.7 & 16.2 & 12.4 & 10.6 & 26.1 & 15.2 & 54.7 \\

\rowcolor{green!3}
MedScissor
& 25.3 & \textbf{87.7} & 29.5 & 32.7 & 16.9 & 12.9 & 10.9 & 29.4 & 16.9 & 56.5 \\

\midrule

\rowcolor{gray!15}
& \multicolumn{10}{c}{
\hspace{-3.0cm}
\emph{Visual token compression ratio ({\color{green!40!black}$\downarrow 70\%$})}}
\\

\rowcolor{blue!3}
FastV {\tiny\textcolor{gray}{[ECCV24]}}
& 22.9 & 85.7 & 27.1 & 30.5 & 16.1 & 12.3 & 10.6 & 27.1 & 15.5 & 54.3 \\

\rowcolor{blue!3}
SparseVLM {\tiny\textcolor{gray}{[ICML25]}}
& 20.2 & 85.9 & 24.2 & 27.7 & 15.1 & 11.7 & 10.1 & 24.1 & 13.9 & 53.1 \\

\rowcolor{blue!3}
ToMe {\tiny\textcolor{gray}{[ICLR23]}}
& 23.7 & \textbf{87.2} & 27.9 & 31.2 & 16.7 & 12.7 & 10.8 & 27.9 & 16.2 & 55.5 \\

\rowcolor{blue!3}
LLaVA-PruMerge {\tiny\textcolor{gray}{[ICCV25]}}
& 21.4 & 86.5 & 25.5 & 28.8 & 15.5 & 11.8 & 10.1 & 25.4 & 14.6 & 54.0 \\

\rowcolor{blue!3}
DART {\tiny\textcolor{gray}{[EMNLP25]}}
& 24.8 & 86.7 & 29.0 & 32.2 & 16.7 & 12.6 & 10.7 & 29.0 & 16.6 & 55.8 \\

\rowcolor{blue!3}
DivPrune {\tiny\textcolor{gray}{[CVPR25]}}
& 23.7 & 86.8 & 28.0 & 31.2 & 16.6 & 12.6 & 10.7 & 27.9 & 16.1 & 55.3 \\

\rowcolor{red!3}
MedPruner {\tiny\textcolor{gray}{[MICCAI26]}}
& 21.1 & 87.2 & 25.1 & 28.8 & 16.0 & 12.3 & 10.5 & 25.1 & 14.6 & 54.2 \\

\rowcolor{red!3}
CARVE {\tiny\textcolor{gray}{[Arxiv26]}}
& 22.6 & 86.7 & 26.5 & 30.1 & 16.2 & 12.3 & 10.5 & 26.5 & 15.4 & 54.7 \\

\rowcolor{green!3}
MedScissor
& \textbf{25.1} & 87.2 & \textbf{29.2} & \textbf{32.4} & \textbf{17.0} & \textbf{12.8} & \textbf{10.9} & \textbf{29.1} & \textbf{16.8} & \textbf{56.2} \\

\midrule

\rowcolor{gray!15}
& \multicolumn{10}{c}{
\hspace{-3.0cm}
\emph{Visual token compression ratio ({\color{green!40!black}$\downarrow 90\%$})}}
\\

\rowcolor{blue!3}
FastV {\tiny\textcolor{gray}{[ECCV24]}}
& 9.0 & 80.7 & 12.5 & 17.6 & 12.0 & 10.1 & 9.1 & 12.5 & 7.6 & 44.9 \\

\rowcolor{blue!3}
SparseVLM {\tiny\textcolor{gray}{[ICML25]}}
& 17.4 & 85.1 & 21.1 & 25.0 & 14.1 & 11.0 & 9.7 & 21.0 & 12.1 & 51.3 \\

\rowcolor{blue!3}
ToMe {\tiny\textcolor{gray}{[ICLR23]}}
& 19.6 & \textbf{86.5} & 23.5 & 27.3 & 15.3 & 11.8 & 10.2 & 23.5 & 13.7 & 53.1 \\

\rowcolor{blue!3}
LLaVA-PruMerge {\tiny\textcolor{gray}{[ICCV25]}}
& 19.0 & 85.5 & 22.8 & 26.5 & 14.6 & 11.3 & 9.8 & 22.8 & 13.1 & 52.2 \\

\rowcolor{blue!3}
DART {\tiny\textcolor{gray}{[EMNLP25]}}
& \textbf{21.8} & 85.6 & \textbf{25.5} & \textbf{29.0} & \textbf{15.4} & 11.9 & 10.2 & \textbf{25.4} & \textbf{14.5} & \textbf{53.7} \\

\rowcolor{blue!3}
DivPrune {\tiny\textcolor{gray}{[CVPR25]}}
& 21.1 & 85.5 & 24.7 & 28.4 & 15.4 & \textbf{11.9} & 10.2 & 24.6 & 14.2 & 53.3 \\

\rowcolor{red!3}
MedPruner {\tiny\textcolor{gray}{[MICCAI26]}}
& 18.6 & 86.3 & 22.5 & 26.3 & 14.8 & 11.6 & 10.1 & 22.5 & 13.0 & 52.5 \\

\rowcolor{red!3}
CARVE {\tiny\textcolor{gray}{[Arxiv26]}}
& 20.7 & 85.4 & 24.4 & 28.2 & 15.4 & 11.9 & 10.2 & 24.4 & 14.1 & 53.1 \\

\rowcolor{green!3}
MedScissor
& 19.6 & 85.8 & 23.5 & 27.2 & 15.3 & 11.8 & \textbf{10.2} & 23.5 & 13.7 & 52.7 \\

\end{longtable}
\vspace{-15pt}
\endgroup

\begingroup
\fontsize{8}{13}\selectfont
\renewcommand{\arraystretch}{0.75}
\setlength{\tabcolsep}{2.5pt}
\centering

\captionof{table}{\textbf{Additional accuracy evaluation metrics of baselines on SLAKE at different compression ratios.}
{\color{blue!30}Blue} denotes general compression methods, {\color{red!30}Red} denotes medical compression methods. Best results for each ratio are highlighted in \textbf{bold black font}.}
\vspace{-5pt}
\label{table11}
\addtocounter{table}{-1}

\begin{longtable}{lcc|ccccccc|c}

\toprule[1.5pt]

\textbf{Method}
& \textbf{Open} & \textbf{Close}
& \textbf{F1} & \textbf{BLEU-1} & \textbf{BLEU-2} & \textbf{BLEU-3}
& \textbf{BLEU-4} & \textbf{ROUGE-L} & \textbf{METEOR} & \textbf{All} \\
\midrule
\endfirsthead
\multicolumn{11}{c}{\textit{\tablename\ \thetable{} -- continued from previous page}}\\
\toprule[1.5pt]
\textbf{Method}
& \textbf{Open} & \textbf{Close}
& \textbf{F1} & \textbf{BLEU-1} & \textbf{BLEU-2} & \textbf{BLEU-3}
& \textbf{BLEU-4} & \textbf{ROUGE-L} & \textbf{METEOR} & \textbf{All} \\
\midrule
\endhead
\midrule
\multicolumn{11}{r}{\textit{Continued on next page}}\\
\endfoot
\bottomrule[1.5pt]
\endlastfoot

\textcolor{gray}{Lingshu-7B}
& \textcolor{gray}{73.5} & \textcolor{gray}{82.3} & \textcolor{gray}{81.6}
& \textcolor{gray}{80.9} & \textcolor{gray}{52.6} & \textcolor{gray}{33.7}
& \textcolor{gray}{25.7} & \textcolor{gray}{81.3} & \textcolor{gray}{58.7} & \textcolor{gray}{77.0} \\

\rowcolor{gray!15}
& \multicolumn{10}{c}{
\hspace{-3.0cm}
\emph{Visual token compression ratio ({\color{green!40!black}$\downarrow 50\%$})}}
\\

\rowcolor{blue!3} FastV {\tiny\textcolor{gray}{[ECCV24]}}
& 70.6 & 79.3 & 79.7 & 79.0 & 50.4 & 32.2 & 24.6 & 79.3 & 56.7 & 74.1 \\
\rowcolor{blue!3} SparseVLM {\tiny\textcolor{gray}{[ICML25]}}
& 70.1 & 81.8 & 78.6 & 77.8 & 50.1 & 32.1 & 24.4 & 78.3 & 56.2 & 74.7 \\
\rowcolor{blue!3} ToMe {\tiny\textcolor{gray}{[ICLR23]}}
& 72.1 & 81.2 & 80.3 & 79.7 & 51.4 & 33.1 & \textbf{25.4} & 80.0 & 57.5 & 75.7 \\
\rowcolor{blue!3} LLaVA-PruMerge {\tiny\textcolor{gray}{[ICCV25]}}
& 66.5 & 75.5 & 75.2 & 74.5 & 47.4 & 30.3 & 23.1 & 74.9 & 53.5 & 70.1 \\
\rowcolor{blue!3} DART {\tiny\textcolor{gray}{[EMNLP25]}}
& \textbf{72.5} & 81.4 & \textbf{81.1} & \textbf{80.5} & 51.7 & 33.1 & 25.3 & \textbf{80.7} & \textbf{58.1} & 76.1 \\
\rowcolor{blue!3} DivPrune {\tiny\textcolor{gray}{[CVPR25]}}
& 71.7 & 81.9 & 79.9 & 79.3 & 51.3 & 33.0 & 25.3 & 79.6 & 57.3 & 75.8 \\
\rowcolor{red!3} MedPruner {\tiny\textcolor{gray}{[MICCAI26]}}
& 72.5 & \textbf{82.4} & 81.1 & 80.4 & 51.7 & 32.8 & 25.0 & 80.6 & 58.0 & \textbf{76.4} \\
\rowcolor{red!3} CARVE {\tiny\textcolor{gray}{[Arxiv26]}}
& 72.1 & 80.8 & 80.6 & 80.1 & 51.1 & 32.7 & 25.0 & 80.1 & 57.2 & 75.6 \\
\rowcolor{green!3} MedScissor
& 72.2 & 81.8 & 80.6 & 80.0 & \textbf{51.8} & \textbf{33.1} & 25.3 & 80.1 & 57.8 & 76.0 \\

\midrule

\rowcolor{gray!15}
& \multicolumn{10}{c}{
\hspace{-3.0cm}
\emph{Visual token compression ratio ({\color{green!40!black}$\downarrow 70\%$})}}
\\

\rowcolor{blue!3} FastV {\tiny\textcolor{gray}{[ECCV24]}}
& 66.5 & 73.2 & 75.8 & 75.4 & 47.7 & 30.8 & 23.6 & 75.4 & 53.5 & 69.2 \\
\rowcolor{blue!3} SparseVLM {\tiny\textcolor{gray}{[ICML25]}}
& 68.9 & 79.9 & 77.8 & 76.9 & 49.3 & 31.6 & 24.1 & 77.4 & 55.4 & 73.3 \\
\rowcolor{blue!3} ToMe {\tiny\textcolor{gray}{[ICLR23]}}
& 70.7 & 79.9 & 79.1 & 78.6 & 50.5 & 32.3 & 24.9 & 78.7 & 56.5 & 74.4 \\
\rowcolor{blue!3} LLaVA-PruMerge {\tiny\textcolor{gray}{[ICCV25]}}
& 63.9 & 73.1 & 72.9 & 72.3 & 45.5 & 28.9 & 22.1 & 72.6 & 51.3 & 67.6 \\
\rowcolor{blue!3} DART {\tiny\textcolor{gray}{[EMNLP25]}}
& 71.8 & 80.2 & \textbf{80.5} & \textbf{79.9} & \textbf{51.4} & \textbf{32.9} & \textbf{25.3} & \textbf{80.0} & 57.5 & 75.2 \\
\rowcolor{blue!3} DivPrune {\tiny\textcolor{gray}{[CVPR25]}}
& 69.7 & 79.4 & 78.5 & 77.8 & 49.8 & 31.8 & 24.4 & 78.2 & 55.8 & 73.6 \\
\rowcolor{red!3} MedPruner {\tiny\textcolor{gray}{[MICCAI26]}}
& 70.3 & \textbf{80.9} & 79.5 & 78.8 & 50.5 & 32.0 & 24.5 & 79.0 & 56.7 & 74.6 \\
\rowcolor{red!3} CARVE {\tiny\textcolor{gray}{[Arxiv26]}}
& 70.8 & 78.5 & 79.5 & 79.0 & 50.6 & 32.3 & 24.8 & 79.0 & 56.5 & 73.9 \\
\rowcolor{green!3} MedScissor
& \textbf{71.9} & 80.5 & 80.1 & 79.5 & 51.3 & 32.8 & 25.0 & 79.8 & \textbf{57.5} & \textbf{75.3} \\

\midrule

\rowcolor{gray!15}
& \multicolumn{10}{c}{
\hspace{-3.0cm}
\emph{Visual token compression ratio ({\color{green!40!black}$\downarrow 90\%$})}}
\\

\rowcolor{blue!3} FastV {\tiny\textcolor{gray}{[ECCV24]}}
& 53.2 & 58.7 & 63.2 & 64.1 & 40.0 & 26.6 & 21.0 & 62.6 & 43.7 & 55.4 \\
\rowcolor{blue!3} SparseVLM {\tiny\textcolor{gray}{[ICML25]}}
& 60.4 & 73.4 & 70.2 & 69.6 & 45.1 & 29.0 & 22.2 & 69.9 & 50.5 & 65.6 \\
\rowcolor{blue!3} ToMe {\tiny\textcolor{gray}{[ICLR23]}}
& \textbf{67.8} & 75.8 & \textbf{76.7} & \textbf{76.0} & \textbf{48.3} & \textbf{30.9} & 23.6 & \textbf{76.4} & \textbf{54.3} & \textbf{71.0} \\
\rowcolor{blue!3} LLaVA-PruMerge {\tiny\textcolor{gray}{[ICCV25]}}
& 59.2 & 70.3 & 68.4 & 68.2 & 43.1 & 27.7 & 21.2 & 68.1 & 48.3 & 63.6 \\
\rowcolor{blue!3} DART {\tiny\textcolor{gray}{[EMNLP25]}}
& 66.2 & 74.0 & 74.9 & 74.8 & 47.8 & 30.8 & \textbf{23.7} & 74.4 & 53.0 & 69.3 \\
\rowcolor{blue!3} DivPrune {\tiny\textcolor{gray}{[CVPR25]}}
& 64.6 & 75.6 & 74.0 & 73.6 & 46.8 & 30.2 & 23.3 & 73.7 & 52.2 & 69.0 \\
\rowcolor{red!3} MedPruner {\tiny\textcolor{gray}{[MICCAI26]}}
& 66.0 & \textbf{76.4} & 75.8 & 75.0 & 47.3 & 30.0 & 22.9 & 75.3 & 53.4 & 70.1 \\
\rowcolor{red!3} CARVE {\tiny\textcolor{gray}{[Arxiv26]}}
& 65.2 & 73.3 & 74.4 & 74.1 & 47.1 & 30.1 & 23.2 & 73.8 & 52.5 & 68.4 \\
\rowcolor{green!3} MedScissor
& 67.2 & 76.2 & 76.0 & 75.4 & 47.9 & 30.6 & 23.4 & 75.7 & 53.8 & 70.8 \\

\end{longtable}
\vspace{-15pt}
\endgroup

% Requires the longtable package.
\begingroup
\fontsize{8}{13}\selectfont
\renewcommand{\arraystretch}{0.75}
\setlength{\tabcolsep}{2.5pt}
\centering

\captionof{table}{\textbf{Additional accuracy evaluation metrics of baselines on VQA-RAD at different compression ratios.}
{\color{blue!30}Blue} denotes general compression methods, {\color{red!30}Red} denotes medical compression methods. Best results for each ratio are highlighted in \textbf{bold black font}.}
\vspace{-5pt}
\label{table12}
\addtocounter{table}{-1}

\begin{longtable}{lcc|ccccccc|c}

\toprule[1.5pt]

\textbf{Method}
& \textbf{Open} & \textbf{Close}
& \textbf{F1} & \textbf{BLEU-1} & \textbf{BLEU-2} & \textbf{BLEU-3}
& \textbf{BLEU-4} & \textbf{ROUGE-L} & \textbf{METEOR} & \textbf{All} \\
\midrule
\endfirsthead

\multicolumn{11}{c}{\textit{\tablename\ \thetable{} -- continued from previous page}}\\
\toprule[1.5pt]
\textbf{Method}
& \textbf{Open} & \textbf{Close}
& \textbf{F1} & \textbf{BLEU-1} & \textbf{BLEU-2} & \textbf{BLEU-3}
& \textbf{BLEU-4} & \textbf{ROUGE-L} & \textbf{METEOR} & \textbf{All} \\
\midrule
\endhead

\midrule
\multicolumn{11}{r}{\textit{Continued on next page}}\\
\endfoot

\bottomrule[1.5pt]
\endlastfoot

\textcolor{gray}{Lingshu-7B}
& \textcolor{gray}{26.0} & \textcolor{gray}{74.9} & \textcolor{gray}{39.2}
& \textcolor{gray}{39.0} & \textcolor{gray}{21.5} & \textcolor{gray}{17.1}
& \textcolor{gray}{13.6} & \textcolor{gray}{39.0} & \textcolor{gray}{24.3} & \textcolor{gray}{53.2} \\

\rowcolor{gray!15}
& \multicolumn{10}{c}{
\hspace{-3.0cm}
\emph{Visual token compression ratio ({\color{green!40!black}$\downarrow 50\%$})}}
\\

\rowcolor{blue!3} FastV {\tiny\textcolor{gray}{[ECCV24]}}
& 24.3 & 71.5 & 36.3 & 37.1 & 19.6 & 15.2 & 12.5 & 36.0 & 21.8 & 50.6 \\
\rowcolor{blue!3} SparseVLM {\tiny\textcolor{gray}{[ICML25]}}
& 25.8 & 74.3 & 39.4 & 38.4 & \textbf{21.0} & \textbf{15.8} & 12.7 & \textbf{39.4} & \textbf{23.9} & 52.8 \\
\rowcolor{blue!3} ToMe {\tiny\textcolor{gray}{[ICLR23]}}
& 25.3 & 73.5 & 38.8 & 38.6 & 20.8 & 16.2 & 13.0 & 38.6 & 23.6 & 52.1 \\
\rowcolor{blue!3} LLaVA-PruMerge {\tiny\textcolor{gray}{[ICCV25]}}
& 24.8 & 75.1 & 36.5 & 36.1 & 17.1 & 13.5 & 11.1 & 36.5 & 19.8 & 52.8 \\
\rowcolor{blue!3} DART {\tiny\textcolor{gray}{[EMNLP25]}}
& 22.3 & 74.3 & 36.2 & 36.0 & 19.0 & 14.6 & 12.1 & 36.0 & 21.6 & 51.2 \\
\rowcolor{blue!3} DivPrune {\tiny\textcolor{gray}{[CVPR25]}}
& 23.8 & 75.5 & 37.5 & 37.0 & 18.8 & 14.7 & 12.1 & 37.3 & 21.8 & 52.6 \\
\rowcolor{red!3} MedPruner {\tiny\textcolor{gray}{[MICCAI26]}}
& \textbf{26.8} & 73.5 & 39.3 & 38.5 & 20.2 & 15.5 & 12.5 & 39.3 & 23.1 & 52.8 \\
\rowcolor{red!3} CARVE {\tiny\textcolor{gray}{[Arxiv26]}}
& 25.8 & 74.7 & \textbf{39.5} & \textbf{38.8} & 20.2 & 15.3 & 12.5 & 39.3 & 23.6 & 53.0 \\
\rowcolor{green!3} MedScissor
& 26.0 & \textbf{76.9} & 38.5 & 37.7 & 20.4 & 15.8 & \textbf{12.8} & 38.5 & 23.3 & \textbf{54.3} \\

\midrule

\rowcolor{gray!15}
& \multicolumn{10}{c}{
\hspace{-3.0cm}
\emph{Visual token compression ratio ({\color{green!40!black}$\downarrow 70\%$})}}
\\

\rowcolor{blue!3} FastV {\tiny\textcolor{gray}{[ECCV24]}}
& 19.3 & 69.5 & 32.8 & 33.1 & 17.8 & 14.0 & 11.8 & 32.5 & 19.9 & 47.2 \\
\rowcolor{blue!3} SparseVLM {\tiny\textcolor{gray}{[ICML25]}}
& 25.3 & 75.1 & 36.7 & 36.7 & 20.3 & 15.7 & 12.6 & 36.7 & 22.0 & 53.0 \\
\rowcolor{blue!3} ToMe {\tiny\textcolor{gray}{[ICLR23]}}
& 25.8 & 73.9 & 38.9 & 38.1 & 20.4 & \textbf{15.9} & \textbf{12.8} & 38.9 & 23.3 & 52.6 \\
\rowcolor{blue!3} LLaVA-PruMerge {\tiny\textcolor{gray}{[ICCV25]}}
& \textbf{26.3} & 75.5 & 37.4 & 37.3 & 18.7 & 14.2 & 11.5 & 37.4 & 21.1 & \textbf{53.7} \\
\rowcolor{blue!3} DART {\tiny\textcolor{gray}{[EMNLP25]}}
& 20.8 & \textbf{76.3} & 32.3 & 33.1 & 17.1 & 13.7 & 11.6 & 32.2 & 18.6 & 51.7 \\
\rowcolor{blue!3} DivPrune {\tiny\textcolor{gray}{[CVPR25]}}
& 21.8 & 75.5 & 35.1 & 34.8 & 18.8 & 14.5 & 12.0 & 35.1 & 21.1 & 51.7 \\
\rowcolor{red!3} MedPruner {\tiny\textcolor{gray}{[MICCAI26]}}
& 24.8 & 72.3 & \textbf{39.2} & \textbf{38.6} & \textbf{20.6} & 15.5 & 12.7 & \textbf{39.2} & 23.6 & 51.2 \\
\rowcolor{red!3} CARVE {\tiny\textcolor{gray}{[Arxiv26]}}
& 23.3 & 69.9 & 37.4 & 37.1 & 19.3 & 14.7 & 12.2 & 37.2 & 21.8 & 49.2 \\
\rowcolor{green!3} MedScissor
& 25.0 & 76.1 & \textbf{39.9} & 38.6 & 20.3 & 15.5 & 12.7 & \textbf{39.9} & \textbf{23.9} & 53.4 \\

\midrule

\rowcolor{gray!15}
& \multicolumn{10}{c}{
\hspace{-3.0cm}
\emph{Visual token compression ratio ({\color{green!40!black}$\downarrow 90\%$})}}
\\

\rowcolor{blue!3} FastV {\tiny\textcolor{gray}{[ECCV24]}}
& 15.3 & 64.3 & 26.7 & 28.3 & 15.6 & 12.9 & 10.9 & 26.7 & 15.4 & 42.6 \\
\rowcolor{blue!3} SparseVLM {\tiny\textcolor{gray}{[ICML25]}}
& 19.3 & 73.5 & 30.6 & 31.0 & 16.7 & 13.3 & 10.9 & 30.6 & 17.2 & 49.5 \\
\rowcolor{blue!3} ToMe {\tiny\textcolor{gray}{[ICLR23]}}
& 24.3 & 71.9 & 35.0 & 36.1 & 19.3 & 14.9 & 12.3 & 35.0 & 20.5 & 50.8 \\
\rowcolor{blue!3} LLaVA-PruMerge {\tiny\textcolor{gray}{[ICCV25]}}
& 24.3 & 71.9 & 34.4 & 34.7 & 18.3 & 14.4 & 11.5 & 34.4 & 19.8 & 50.8 \\
\rowcolor{blue!3} DART {\tiny\textcolor{gray}{[EMNLP25]}}
& 22.3 & 74.3 & 31.8 & 32.8 & 17.3 & 13.6 & 11.4 & 31.8 & 18.2 & 51.2 \\
\rowcolor{blue!3} DivPrune {\tiny\textcolor{gray}{[CVPR25]}}
& 21.8 & 70.7 & 31.0 & 32.6 & 18.3 & 14.5 & 11.9 & 31.0 & 18.6 & 49.0 \\
\rowcolor{red!3} MedPruner {\tiny\textcolor{gray}{[MICCAI26]}}
& 22.3 & 66.7 & 33.7 & 34.2 & 17.8 & 14.3 & 11.9 & 33.7 & 19.3 & 47.0 \\
\rowcolor{red!3} CARVE {\tiny\textcolor{gray}{[Arxiv26]}}
& 21.3 & 68.7 & 31.8 & 33.2 & 16.9 & 13.9 & 11.7 & 31.7 & 18.0 & 47.7 \\
\rowcolor{green!3} MedScissor
& \textbf{26.0} & 72.9 & \textbf{38.0} & \textbf{38.4} & \textbf{20.0} & \textbf{15.1} & \textbf{12.5} & \textbf{37.8} & \textbf{22.0} & \textbf{52.1} \\

\end{longtable}
\vspace{-15pt}
\endgroup

\begingroup
\fontsize{8}{13}\selectfont
\renewcommand{\arraystretch}{0.75}
\setlength{\tabcolsep}{2.5pt}
\centering

\captionof{table}{\textbf{Additional accuracy evaluation metrics of baselines on MMMU-Med at different compression ratios.}
{\color{blue!30}Blue} denotes general compression methods, {\color{red!30}Red} denotes medical compression methods. Best results for each ratio are highlighted in \textbf{bold black font}.}
\vspace{-5pt}
\label{table13}
\addtocounter{table}{-1}

\begin{longtable}{lcc|ccccccc|c}

\toprule[1.5pt]

\textbf{Method}
& \textbf{Open} & \textbf{Close}
& \textbf{F1} & \textbf{BLEU-1} & \textbf{BLEU-2} & \textbf{BLEU-3}
& \textbf{BLEU-4} & \textbf{ROUGE-L} & \textbf{METEOR} & \textbf{All} \\
\midrule
\endfirsthead
\multicolumn{11}{c}{\textit{\tablename\ \thetable{} -- continued from previous page}}\\
\toprule[1.5pt]
\textbf{Method}
& \textbf{Open} & \textbf{Close}
& \textbf{F1} & \textbf{BLEU-1} & \textbf{BLEU-2} & \textbf{BLEU-3}
& \textbf{BLEU-4} & \textbf{ROUGE-L} & \textbf{METEOR} & \textbf{All} \\
\midrule
\endhead
\midrule
\multicolumn{11}{r}{\textit{Continued on next page}}\\
\endfoot
\bottomrule[1.5pt]
\endlastfoot

\textcolor{gray}{Lingshu-7B}
& \textcolor{gray}{42.5} & \textcolor{gray}{55.1} & \textcolor{gray}{30.8}
& \textcolor{gray}{35.8} & \textcolor{gray}{15.6} & \textcolor{gray}{12.5}
& \textcolor{gray}{11.4} & \textcolor{gray}{30.8} & \textcolor{gray}{16.0} & \textcolor{gray}{54.8} \\

\rowcolor{gray!15}
& \multicolumn{10}{c}{
\hspace{-3.0cm}
\emph{Visual token compression ratio ({\color{green!40!black}$\downarrow 50\%$})}}
\\

\rowcolor{blue!3} FastV {\tiny\textcolor{gray}{[ECCV24]}}
& 34.9 & 50.0 & 23.3 & 28.7 & 13.6 & 11.4 & 10.5 & 23.3 & 12.2 & 49.7 \\
\rowcolor{blue!3} SparseVLM {\tiny\textcolor{gray}{[ICML25]}}
& 27.4 & 51.9 & 22.4 & 28.9 & 13.6 & 11.3 & 10.4 & 22.4 & 11.2 & 51.3 \\
\rowcolor{blue!3} ToMe {\tiny\textcolor{gray}{[ICLR23]}}
& 34.9 & 51.3 & 25.8 & 30.9 & 14.2 & 11.6 & 10.7 & 25.8 & 13.5 & 51.0 \\
\rowcolor{blue!3} LLaVA-PruMerge {\tiny\textcolor{gray}{[ICCV25]}}
& 27.4 & 49.5 & 19.1 & 25.2 & 12.5 & 10.6 & 9.9 & 19.1 & 9.8 & 49.0 \\
\rowcolor{blue!3} DART {\tiny\textcolor{gray}{[EMNLP25]}}
& \textbf{39.9} & 51.6 & \textbf{29.1} & \textbf{34.7} & \textbf{15.2} & \textbf{12.3} & \textbf{11.2} & \textbf{29.1} & \textbf{14.8} & 51.3 \\
\rowcolor{blue!3} DivPrune {\tiny\textcolor{gray}{[CVPR25]}}
& 37.4 & 52.7 & 26.6 & 32.4 & 14.7 & 12.0 & 11.0 & 26.6 & 13.6 & 52.3 \\
\rowcolor{red!3} MedPruner {\tiny\textcolor{gray}{[MICCAI26]}}
& 37.4 & 52.8 & 26.6 & 32.1 & 14.4 & 11.7 & 10.7 & 26.6 & 13.5 & \textbf{52.5} \\
\rowcolor{red!3} CARVE {\tiny\textcolor{gray}{[Arxiv26]}}
& 29.9 & 51.4 & 21.6 & 27.6 & 13.3 & 11.1 & 10.3 & 21.6 & 11.0 & 50.9 \\
\rowcolor{green!3} MedScissor
& 32.5 & \textbf{52.9} & 21.7 & 27.8 & 13.4 & 11.2 & 10.4 & 21.7 & 11.1 & 52.4 \\

\midrule

\rowcolor{gray!15}
& \multicolumn{10}{c}{
\hspace{-3.0cm}
\emph{Visual token compression ratio ({\color{green!40!black}$\downarrow 70\%$})}}
\\

\rowcolor{blue!3} FastV {\tiny\textcolor{gray}{[ECCV24]}}
& 24.9 & 47.1 & 15.8 & 21.9 & 12.0 & 10.5 & 9.9 & 15.8 & 8.5 & 46.6 \\
\rowcolor{blue!3} SparseVLM {\tiny\textcolor{gray}{[ICML25]}}
& 24.9 & \textbf{51.0} & 19.9 & 26.4 & 12.8 & 10.8 & 10.0 & 19.9 & 9.9 & 50.4 \\
\rowcolor{blue!3} ToMe {\tiny\textcolor{gray}{[ICLR23]}}
& \textbf{34.9} & 49.8 & 20.8 & 26.4 & 13.1 & 11.1 & 10.3 & 20.8 & 11.0 & 49.5 \\
\rowcolor{blue!3} LLaVA-PruMerge {\tiny\textcolor{gray}{[ICCV25]}}
& 19.9 & 48.5 & 17.4 & 24.2 & 12.2 & 10.5 & 9.8 & 17.4 & 8.7 & 47.8 \\
\rowcolor{blue!3} DART {\tiny\textcolor{gray}{[EMNLP25]}}
& 29.9 & 49.6 & 21.6 & 27.9 & 13.6 & \textbf{11.4} & \textbf{10.6} & 21.6 & 11.1 & 49.1 \\
\rowcolor{blue!3} DivPrune {\tiny\textcolor{gray}{[CVPR25]}}
& 32.4 & 50.5 & 19.1 & 25.4 & 12.8 & 10.9 & 10.2 & 19.1 & 9.8 & 50.1 \\
\rowcolor{red!3} MedPruner {\tiny\textcolor{gray}{[MICCAI26]}}
& 32.4 & 50.8 & 21.6 & 27.6 & 13.3 & 11.1 & 10.3 & 21.6 & 11.0 & 50.4 \\
\rowcolor{red!3} CARVE {\tiny\textcolor{gray}{[Arxiv26]}}
& 29.9 & 50.5 & \textbf{24.1} & \textbf{29.9} & \textbf{13.8} & 11.4 & 10.5 & \textbf{24.1} & \textbf{12.3} & 50.1 \\
\rowcolor{green!3} MedScissor
& 30.0 & 50.9 & 19.2 & 25.8 & 13.1 & 11.2 & 10.5 & 19.2 & 9.9 & \textbf{50.5} \\

\midrule

\rowcolor{gray!15}
& \multicolumn{10}{c}{
\hspace{-3.0cm}
\emph{Visual token compression ratio ({\color{green!40!black}$\downarrow 90\%$})}}
\\

\rowcolor{blue!3} FastV {\tiny\textcolor{gray}{[ECCV24]}}
& 24.9 & 43.6 & 19.1 & \textbf{25.2} & 12.5 & 10.6 & 9.9 & 19.1 & 9.8 & 43.2 \\
\rowcolor{blue!3} SparseVLM {\tiny\textcolor{gray}{[ICML25]}}
& 22.4 & \textbf{48.1} & 17.4 & 24.4 & 12.5 & 10.7 & 10.1 & 17.4 & 8.7 & \textbf{47.5} \\
\rowcolor{blue!3} ToMe {\tiny\textcolor{gray}{[ICLR23]}}
& 27.4 & 47.9 & 16.6 & 22.7 & 11.7 & 10.1 & 9.5 & 16.6 & 8.6 & 47.4 \\
\rowcolor{blue!3} LLaVA-PruMerge {\tiny\textcolor{gray}{[ICCV25]}}
& 12.4 & 47.2 & 9.9 & 17.4 & 10.6 & 9.6 & 9.2 & 9.9 & 4.9 & 46.4 \\
\rowcolor{blue!3} DART {\tiny\textcolor{gray}{[EMNLP25]}}
& 19.9 & 48.1 & 14.1 & 21.2 & 12.0 & 10.6 & \textbf{10.0} & 14.1 & 7.3 & 47.4 \\
\rowcolor{blue!3} DivPrune {\tiny\textcolor{gray}{[CVPR25]}}
& 19.9 & 47.7 & 12.4 & 19.7 & 11.1 & 9.9 & 9.4 & 12.4 & 6.2 & 47.1 \\
\rowcolor{red!3} MedPruner {\tiny\textcolor{gray}{[MICCAI26]}}
& 22.4 & 47.4 & 17.4 & 24.4 & 12.4 & 10.7 & 10.0 & 17.4 & 8.6 & 46.9 \\
\rowcolor{red!3} CARVE {\tiny\textcolor{gray}{[Arxiv26]}}
& 14.9 & 47.4 & 9.9 & 17.4 & 10.6 & 9.5 & 9.2 & 9.9 & 4.9 & 46.7 \\
\rowcolor{green!3} MedScissor
& \textbf{27.5} & 47.9 & \textbf{19.1} & 25.0 & \textbf{12.7} & \textbf{10.9} & \textbf{10.2} & \textbf{19.1} & \textbf{10.5} & 47.4 \\

\end{longtable}
\vspace{-15pt}
\endgroup

% Requires the longtable and capt-of packages.
\begingroup
\fontsize{8}{13}\selectfont
\renewcommand{\arraystretch}{0.75}
\setlength{\tabcolsep}{3.2pt}
\centering

\captionof{table}{\textbf{Additional accuracy evaluation metrics of baselines on 3D-RAD at different compression ratios.}
{\color{blue!30}Blue} denotes general compression methods, {\color{red!30}Red} denotes medical compression methods. Best results for each ratio are highlighted in \textbf{bold black font}.}
\vspace{-5pt}
\label{table14}
\addtocounter{table}{-1}

\begin{longtable}{lccccccc|cccc|c}
\toprule[1.5pt]

\multirow{2}{*}{\textbf{Method}}
& \multicolumn{7}{c|}{\textbf{Open}}
& \multicolumn{4}{c|}{\textbf{Close}}
& \multirow{2}{*}{\textbf{All}}
\\

\cmidrule(lr){2-8}
\cmidrule(lr){9-12}

&
\textbf{T1 B-1}
& \textbf{T1 R-1}
& \textbf{T2 B-1}
& \textbf{T2 R-1}
& \textbf{T3 B-1}
& \textbf{T3 R-1}
& \textbf{All}
& \textbf{T4}
& \textbf{T5}
& \textbf{T6}
& \textbf{All}
&
\\

\midrule
\endfirsthead

\multicolumn{13}{c}{\textit{\tablename\ \thetable{} -- continued from previous page}}\\
\toprule[1.5pt]

\multirow{2}{*}{\textbf{Method}}
& \multicolumn{7}{c|}{\textbf{Open}}
& \multicolumn{4}{c|}{\textbf{Close}}
& \multirow{2}{*}{\textbf{All}}
\\

\cmidrule(lr){2-8}
\cmidrule(lr){9-12}

&
\textbf{T1 B-1}
& \textbf{T1 R-1}
& \textbf{T2 B-1}
& \textbf{T2 R-1}
& \textbf{T3 B-1}
& \textbf{T3 R-1}
& \textbf{All}
& \textbf{T4}
& \textbf{T5}
& \textbf{T6}
& \textbf{All}
&
\\

\midrule
\endhead

\midrule
\multicolumn{13}{r}{\textit{Continued on next page}}\\
\endfoot

\bottomrule[1.5pt]
\endlastfoot

\textcolor{gray}{Hulu-Med-7B}
& \textcolor{gray}{32.1}
& \textcolor{gray}{45.9}
& \textcolor{gray}{25.5}
& \textcolor{gray}{38.6}
& \textcolor{gray}{16.6}
& \textcolor{gray}{19.9}
& \textcolor{gray}{25.0}
& \textcolor{gray}{81.0}
& \textcolor{gray}{62.5}
& \textcolor{gray}{79.6}
& \textcolor{gray}{79.0}
& \textcolor{gray}{71.5}
\\

\rowcolor{gray!15}
& \multicolumn{12}{c}{
\hspace{-3.0cm}
\emph{Visual token compression ratio ({\color{green!40!black}$\downarrow 50\%$})}}
\\

\rowcolor{blue!3}
FastV {\tiny\textcolor{gray}{[ECCV24]}}
& 31.4 & 46.4 & 24.6 & 38.2 & 14.9 & 18.5 & 24.0 & 80.4 & 60.4 & 78.8 & 78.3 & 70.8
\\

\rowcolor{blue!3}
SparseVLM {\tiny\textcolor{gray}{[ICML25]}}
& 31.4 & \textbf{46.5} & 24.6 & 38.2 & 14.9 & 18.5 & 24.0 & 80.5 & 60.5 & \textbf{78.9} & 78.4 & 70.9
\\

\rowcolor{blue!3}
ToMe {\tiny\textcolor{gray}{[ICLR23]}}
& \textbf{31.6} & \textbf{46.5} & 25.1 & 38.4 & 13.6 & 17.0 & \textbf{24.1} & 80.5 & 60.8 & \textbf{78.9} & 78.4 & 70.9
\\

\rowcolor{blue!3}
LLaVA-PruMerge {\tiny\textcolor{gray}{[ICCV25]}}
& 31.1 & 46.4 & 24.6 & 38.2 & \textbf{15.4} & \textbf{19.0} & 24.0 & 80.5 & \textbf{61.2} & \textbf{78.9} & 78.4 & 70.9
\\

\rowcolor{blue!3}
DART {\tiny\textcolor{gray}{[EMNLP25]}}
& 30.7 & 46.1 & 24.7 & 38.2 & 15.0 & 18.7 & 23.9 & 80.5 & 60.4 & 78.7 & 78.4 & 70.8
\\

\rowcolor{blue!3}
DivPrune {\tiny\textcolor{gray}{[CVPR25]}}
& 30.8 & 44.5 & 24.8 & 37.9 & 13.2 & 16.8 & 23.6 & 80.1 & 60.8 & \textbf{78.9} & 78.1 & 70.5
\\

\rowcolor{red!3}
MedPruner {\tiny\textcolor{gray}{[MICCAI26]}}
& 31.2 & 45.1 & \textbf{25.3} & 38.4 & 13.3 & 16.8 & 24.0 & 80.8 & 60.9 & 78.7 & 78.6 & \textbf{71.1}
\\

\rowcolor{red!3}
CARVE {\tiny\textcolor{gray}{[Arxiv26]}}
& 31.2 & 45.1 & 25.2 & 38.4 & 13.3 & 16.8 & 24.0 & 80.8 & 60.9 & 78.6 & 78.6 & 71.0
\\

\rowcolor{green!3}
MedScissor
& 31.3 & 45.2 & \textbf{25.3} & \textbf{38.5} & 13.4 & 16.9 & \textbf{24.1} & \textbf{80.9} & 61.0 & 78.8 & \textbf{78.7} & \textbf{71.1}
\\

\midrule

\rowcolor{gray!15}
& \multicolumn{12}{c}{
\hspace{-3.0cm}
\emph{Visual token compression ratio ({\color{green!40!black}$\downarrow 70\%$})}}
\\

\rowcolor{blue!3}
FastV {\tiny\textcolor{gray}{[ECCV24]}}
& 27.9 & 47.2 & 24.3 & 38.2 & 14.7 & 18.5 & 23.1 & 80.4 & 58.8 & 79.1 & 78.2 & 70.5
\\

\rowcolor{blue!3}
SparseVLM {\tiny\textcolor{gray}{[ICML25]}}
& 27.9 & 47.2 & 24.4 & 38.2 & 14.7 & 18.5 & 23.1 & 80.5 & 58.9 & 79.1 & 78.2 & 70.6
\\

\rowcolor{blue!3}
ToMe {\tiny\textcolor{gray}{[ICLR23]}}
& 30.2 & 45.9 & 25.5 & 38.9 & 12.5 & 16.0 & 23.7 & 80.1 & 58.1 & 78.3 & 77.7 & 70.3
\\

\rowcolor{blue!3}
LLaVA-PruMerge {\tiny\textcolor{gray}{[ICCV25]}}
& 28.9 & 46.1 & 25.2 & 38.9 & 14.4 & 18.3 & 23.7 & 80.6 & \textbf{59.4} & \textbf{79.2} & 78.3 & 70.8
\\

\rowcolor{blue!3}
DART {\tiny\textcolor{gray}{[EMNLP25]}}
& 29.0 & 46.7 & 23.9 & 38.0 & \textbf{15.1} & \textbf{18.6} & 23.1 & 80.6 & 59.1 & 79.0 & 78.3 & 70.7
\\

\rowcolor{blue!3}
DivPrune {\tiny\textcolor{gray}{[CVPR25]}}
& 30.5 & 44.2 & 24.5 & 37.5 & 12.7 & 16.3 & 23.3 & 79.5 & 58.1 & 78.4 & 77.3 & 69.8
\\

\rowcolor{red!3}
MedPruner {\tiny\textcolor{gray}{[MICCAI26]}}
& \textbf{31.9} & \textbf{47.6} & \textbf{25.8} & \textbf{39.1} & 13.5 & 16.8 & \textbf{24.5} & \textbf{80.8} & 58.9 & 78.6 & \textbf{78.4} & \textbf{71.0}
\\

\rowcolor{red!3}
CARVE {\tiny\textcolor{gray}{[Arxiv26]}}
& \textbf{31.9} & 47.5 & \textbf{25.8} & 39.0 & 13.4 & 16.7 & 24.4 & 80.7 & 58.8 & 78.5 & 78.3 & 70.9
\\

\rowcolor{green!3}
MedScissor
& \textbf{31.9} & 47.5 & \textbf{25.8} & \textbf{39.1} & 13.4 & 16.8 & \textbf{24.5} & 80.7 & 58.9 & 78.5 & \textbf{78.4} & 70.9
\\

\midrule

\rowcolor{gray!15}
& \multicolumn{12}{c}{
\hspace{-3.0cm}
\emph{Visual token compression ratio ({\color{green!40!black}$\downarrow 90\%$})}}
\\

\rowcolor{blue!3}
FastV {\tiny\textcolor{gray}{[ECCV24]}}
& 22.5 & 42.1 & 23.0 & 37.8 & 13.0 & 16.8 & 20.7 & \textbf{81.0} & 55.5 & 79.0 & 78.3 & 70.3
\\

\rowcolor{blue!3}
SparseVLM {\tiny\textcolor{gray}{[ICML25]}}
& 22.5 & 42.1 & 23.0 & 37.8 & 13.0 & 16.8 & 20.8 & \textbf{81.0} & 55.6 & 79.1 & 78.3 & 70.4
\\

\rowcolor{blue!3}
ToMe {\tiny\textcolor{gray}{[ICLR23]}}
& 28.4 & 46.4 & \textbf{25.2} & 38.5 & 12.4 & 15.9 & 23.2 & 80.4 & 54.2 & 79.0 & 77.7 & 70.1
\\

\rowcolor{blue!3}
LLaVA-PruMerge {\tiny\textcolor{gray}{[ICCV25]}}
& 26.5 & 44.2 & 24.4 & 38.3 & \textbf{13.4} & \textbf{17.3} & 22.5 & 80.9 & \textbf{56.0} & \textbf{79.5} & 78.3 & 70.6
\\

\rowcolor{blue!3}
DART {\tiny\textcolor{gray}{[EMNLP25]}}
& 24.3 & 43.1 & 23.1 & 37.8 & 12.2 & 16.1 & 21.0 & \textbf{81.0} & \textbf{56.0} & 79.4 & \textbf{78.4} & 70.4
\\

\rowcolor{blue!3}
DivPrune {\tiny\textcolor{gray}{[CVPR25]}}
& 27.2 & 45.9 & 24.5 & 38.0 & 11.4 & 15.4 & 22.3 & 78.7 & 53.3 & 78.3 & 76.1 & 68.7
\\

\rowcolor{red!3}
MedPruner {\tiny\textcolor{gray}{[MICCAI26]}}
& \textbf{30.8} & \textbf{48.0} & 25.0 & \textbf{38.9} & 12.6 & 16.4 & \textbf{23.6} & 80.9 & 55.0 & 78.9 & 78.2 & 70.6
\\

\rowcolor{red!3}
CARVE {\tiny\textcolor{gray}{[Arxiv26]}}
& \textbf{30.8} & \textbf{48.0} & 25.0 & \textbf{38.9} & 12.6 & 16.5 & \textbf{23.6} & \textbf{81.0} & 55.0 & 79.0 & 78.2 & \textbf{70.7}
\\

\rowcolor{green!3}
MedScissor
& 30.7 & \textbf{48.0} & 24.9 & 38.8 & 12.5 & 16.4 & 23.5 & 80.9 & 54.9 & 78.9 & 78.1 & 70.6
\\

\end{longtable}

\vspace{-10pt}

\endgroup

Tables~\ref{table10}--\ref{table14} provide a more detailed additional accuracy evaluation to further assess model performance under different question types. For the four 2D medical imaging benchmarks containing open-ended questions, we further evaluate open-ended performance. Since these questions require free-form textual responses, we follow the official evaluation protocols of each benchmark for the primary open-ended metric and additionally report F1, BLEU-1, BLEU-2, BLEU-3, BLEU-4, ROUGE-L, and METEOR to provide a more comprehensive evaluation of response quality. For the 3D medical imaging benchmarks, only 3D-RAD contains open-ended questions, where both open-ended and closed-ended questions are further divided into three tasks. For open-ended questions, we use BLEU-1 as the primary score and additionally report BLEU-1 and ROUGE-1 for each task, while the accuracies of the three tasks are reported separately for closed-ended questions. All accuracy and evaluation metrics are computed following the official settings \citep{Lingshu2026, Hulu-Med2025}.

\section{Further Clarifications and Additional Experiments}

\subsection{Token Scoring and Critical Medical Information Preservation}

Preserving critical visual information while reducing computational overhead remains a key challenge in medical image token compression. Notably, global deviation scores do not directly correspond to lesion importance, as normal anatomical boundaries and imaging artifacts may also exhibit high deviation scores. Therefore, relying on a single scoring criterion may fail to adequately balance dominant semantic information and distinctive local features.

To address this, MedScissor combines local semantic redundancy reduction with global information complementarity for token selection. Specifically, it first groups redundant tokens based on semantic similarity and neighborhood consistency, and then jointly considers within-group centrality and global deviation to preserve both dominant semantic information and distinctive visual features. For large, diffuse, or low-contrast lesions, information preservation depends more on the distinguishability of visual features than on lesion morphology alone.

Experiments across six 2D and two 3D medical imaging benchmarks demonstrate that MedScissor maintains strong downstream task performance and high performance retention across different compression ratios, providing indirect task-level evidence of its effectiveness in preserving critical medical visual information. However, these results do not guarantee the complete preservation of all fine-grained lesion details.

\subsection{Comparison with Additional Related Methods}

Photon \citep{Photon2026} employs a jointly trained visual token compression mechanism to improve the efficiency of 3D medical image understanding. In contrast, MedScissor adopts a training-free compression strategy that can be directly integrated into different pretrained models without additional training, thereby reducing adaptation and deployment costs.

To compare these approaches, we apply MedScissor to the pretrained Photon-S2 model by disabling its original ITS compression mechanism during inference and replacing it with MedScissor for training-free visual token compression. Table~\ref{table15} presents the performance comparison on two 3D medical imaging benchmarks.

\begin{table*}[h]
\fontsize{8}{13}\selectfont
\renewcommand{\arraystretch}{0.8}
\setlength{\tabcolsep}{4pt}
\centering

\caption{\textbf{Performance comparison with Photon on 3D medical imaging benchmarks. Visual token compression ratios are reported in parentheses.}}
\vspace{5pt}
\begin{tabular}{lcc}
\toprule[1.5pt]

\textbf{Method}
& \textbf{M3D-VQA ({\color{green!40!black}$\uparrow$})}
& \textbf{3D-RAD ({\color{green!40!black}$\uparrow$})}
\\

\midrule

\textcolor{gray}{Photon-S2 (w/o Compression)}
& \textcolor{gray}{79.4 (0\%)}
& \textcolor{gray}{72.7 (0\%)}
\\

\midrule

Photon-S2 (ITS)
& \textbf{81.2 (89.1\%)}
& \textbf{74.6 (94.4\%)}
\\

\rowcolor{green!5}
\textbf{Photon-S2 + MedScissor}
& 77.8 (90\%)
& 72.3 (90\%)
\\

\bottomrule[1.5pt]

\end{tabular}

\label{table15}
\vspace{10pt}
\end{table*}

The results show that Photon's jointly trained ITS compression mechanism achieves higher task performance on both 3D medical imaging benchmarks, while MedScissor maintains competitive performance at approximately 90\% visual token compression. Specifically, MedScissor achieves scores of 77.8 and 72.3 on M3D-VQA and 3D-RAD, respectively, corresponding to performance decreases of only 1.6 and 0.4 points compared with the uncompressed Photon-S2 model.

Despite the performance advantages of the jointly trained compression mechanism, MedScissor offers several distinct benefits. First, it requires no additional training and can be directly integrated into different pretrained models, reducing adaptation and deployment costs. Second, while Photon primarily focuses on 3D medical volumes, MedScissor supports both 2D and 3D medical imaging, as demonstrated across six 2D and two 3D benchmarks.

Overall, Photon emphasizes task performance through jointly trained compression, whereas MedScissor achieves effective visual token reduction with strong performance retention without additional training, providing a flexible compression solution for diverse medical imaging scenarios.

\subsection{Performance Variations Across Experimental Settings}

Medical imaging datasets differ in imaging modalities, visual structures, and image characteristics, which may affect visual token redundancy patterns and the effectiveness of different compression strategies. Consequently, performance variations may arise across datasets and compression ratios.

To comprehensively evaluate the applicability of MedScissor, we conduct experiments on six 2D and two 3D medical imaging benchmarks. Although MedScissor does not achieve the best performance on every individual dataset or compression setting, it achieves the highest average performance across all three compression ratios on the 2D benchmarks and remains best-performing or highly competitive on the 3D benchmarks.

Results demonstrate the effectiveness and generalizability of MedScissor across medical imaging scenarios, indicating that its advantages are not limited to a single dataset or compression setting. Nevertheless, dataset characteristics and compression ratios may influence its performance, highlighting the importance of balancing compression efficiency and task performance for specific applications.

\section{Case study}
\label{appendixe}

\begin{figure*}[h]
\vspace{10pt}
  \centering  
  \includegraphics[width=\textwidth]{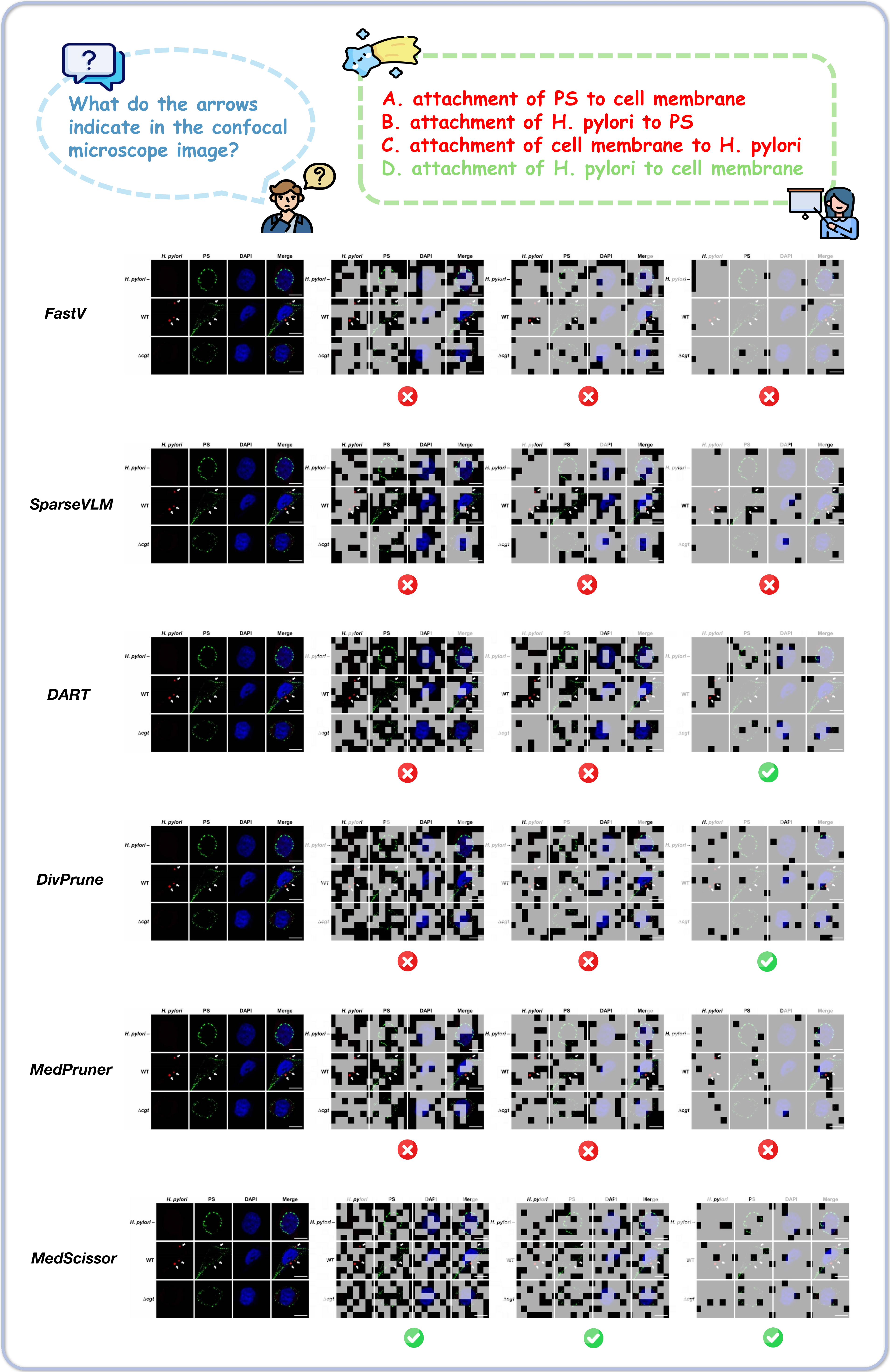}  
  \vspace{-20pt} 
  \caption{\textbf{Token retention visualization of different methods at various compression ratios (1/2).}}
  \label{Fig7}
\end{figure*}

\begin{figure*}[h]
\vspace{10pt}
  \centering  
  \includegraphics[width=\textwidth]{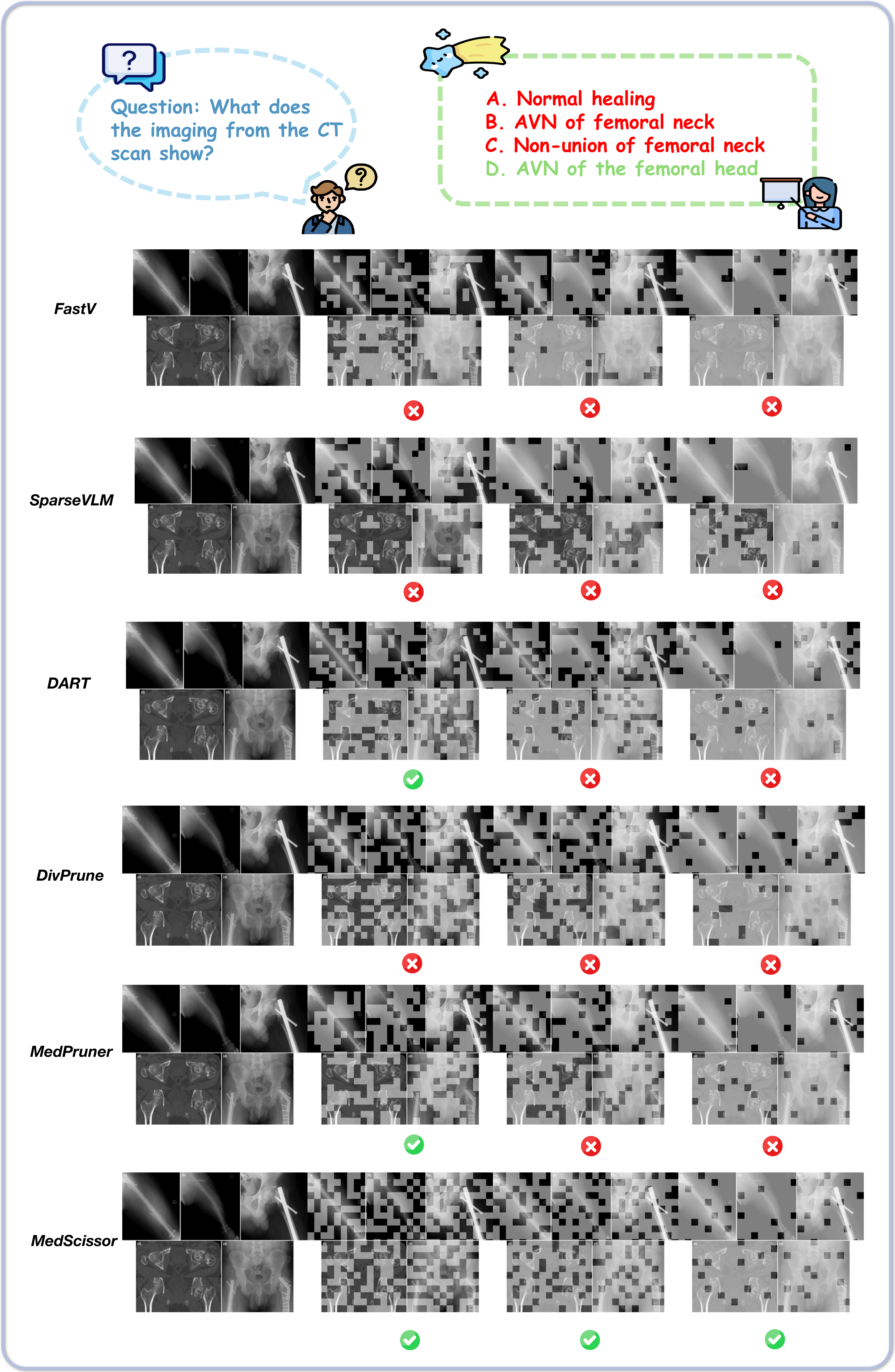}  
  \vspace{-20pt} 
  \caption{\textbf{Token retention visualization of different methods at various compression ratios (2/2).}}
  \label{Fig8}
\end{figure*}

To further analyze the token retention behavior of different methods in medical visual question answering, we conduct a qualitative comparison across three representative cases, as shown in Figures~\ref{Fig7}--\ref{Fig8}. Specifically, Figure~\ref{Fig7} focuses on identifying the attachment of \textit{H. pylori} to the cell membrane in a confocal microscopy image, and Figure~\ref{Fig8} involves recognizing avascular necrosis of the femoral head from medical images. Across these cases, FastV and SparseVLM tend to discard critical visual tokens associated with question-relevant regions, resulting in incorrect predictions under different compression ratios. Although DART, DivPrune, and MedPruner can preserve sufficient information for correct predictions in some cases at relatively low compression ratios, their performance deteriorates as the compression ratio increases, indicating limitations in retaining task-relevant visual information. In contrast, MedScissor consistently preserves informative regions while effectively eliminating redundant background tokens, achieving correct predictions across all evaluated compression ratios in all three cases. This observation suggests that MedScissor achieves a favorable balance between preserving fine-grained pathological details essential for accurate medical reasoning and reducing visual redundancy, even under aggressive compression. These qualitative results further demonstrate the effectiveness and robustness of MedScissor in leveraging local structural variation and global visual deviation for precise visual token compression.

%%%%%%%%%%%%%%%%%%%%%%%%%%%%%%%%%%%%%%%%%%%%%%%%%%%%%%%%%%%%

\end{document}

%% file: math_commands.tex
\usepackage{amsmath,amsfonts,bm}

\def\eqref#1{equation~\ref{#1}}
\def\1{\bm{1}}

\DeclareMathAlphabet{\mathsfit}{\encodingdefault}{\sfdefault}{m}{sl}
\SetMathAlphabet{\mathsfit}{bold}{\encodingdefault}{\sfdefault}{bx}{n}